\documentclass{article}

\usepackage{arxiv}

\usepackage[utf8]{inputenc}
\usepackage[T1]{fontenc}
\usepackage{lmodern}
\usepackage{hyperref}
\usepackage{url}
\usepackage{booktabs}
\usepackage{amsfonts}
\usepackage{nicefrac}
\usepackage[expansion=false]{microtype}
\usepackage{graphicx}
\usepackage{float}
\usepackage[section]{placeins}
\usepackage{amsmath,amssymb,amsthm}
\usepackage{multirow}
\usepackage{array}
\usepackage[dvipsnames]{xcolor}
\usepackage{caption}
\usepackage{subcaption}
\usepackage{rotating}
\usepackage{natbib}
\usepackage{doi}

\usepackage{siunitx}
\newcommand{\eu}{\text{u}}            
\newcommand{\FF}{\textsc{ff}}
\newcommand{\MF}{\textsc{mf}}
\newcommand{\RF}{\textsc{rf}}
\title{Energy-based modelling of a coupled tendon-driven robot finger with locking friction: identification from built-in sensors and prediction of contact behaviour on the Shadow Dexterous Hand}

\author{
  Rajmeet Singh$^{*}$ \\
  Mohamed bin Zayed University of Artificial Intelligence\\
  Abu Dhabi, UAE \\
  \texttt{rajmeetsng@gmail.com}
  \And
  Manveen Kaur \\
  Department of Mechanical Engineering\\
  University of Windsor\\
  Windsor, ON, Canada \\
  \texttt{Kaur79@uwindsor.ca}
  \And
  Shahpour Alirezaee \\
  Department of Mechanical Engineering\\
  University of Windsor\\
  Windsor, ON, Canada \\
  \texttt{s.alirezaee@uwindsor.ca}
  \And
  \vspace{-1em}
  \normalsize\textit{$^{*}$ Corresponding author.}
}

\renewcommand{\shorttitle}{Energy-based modelling of a tendon-driven finger with locking friction}

\hypersetup{
  pdftitle={Energy-based modelling of a coupled tendon-driven robot finger with locking friction},
  pdfsubject={Robotics, Bond graph modelling, Dexterous manipulation},
  pdfauthor={Rajmeet Singh, Manveen Kaur, Shahpour Alirezaee},
  pdfkeywords={Bond graph, Tendon-driven finger, Dexterous robot hand, Dry friction, System identification},
  colorlinks=true,
  citecolor=blue,
  linkcolor=blue,
  urlcolor=blue
}

\begin{document}
\maketitle

\begin{abstract}
Dexterous robot hands are usually simulated with ideal joint actuators, which leave out the tendon transmission and the dry friction that dominate their slow, contact-rich motion. This paper presents an energy-based bond graph model of one finger of the Shadow Dexterous Hand~E that keeps this transmission: three DC motor drives, elastic antagonistic tendons, a single tendon pair that drives the two distal joints together, the link dynamics, joint stops, fingertip contact and dry friction at every joint. Friction is realised by a locking bond-graph element, a friction spring in series with a slip resistance, which reproduces the Dahl model, holds a joint at rest and conserves energy; on the coupled joints it grows with the tendon force. The parameters are identified only from the hand's joint sensors and tendon strain gauges, hanging weights and a kitchen scale, under a software safety supervisor. On the first finger the model reproduces an independent faster motion within \SI{1.1}{\degree} RMS. Without refitting, it predicts that when the fingertip presses on a compliant surface the middle joint locks by static friction at \SI{52}{\degree} (measured \SI{53}{\degree}) while the distal joint keeps curling; the same model without joint friction instead opens the middle joint by \SI{11}{\degree} and underestimates the peak force by \SI{44}{\percent}. The procedure also identifies the middle and ring fingers, whose joint angles are reproduced within \SI{0.9}{\degree} RMS, and shows that the effort signals of identical motors differ by up to 2.5 times in scale and can differ in sign.
\end{abstract}

\keywords{Bond graph \and Tendon-driven finger \and Dexterous robot hand \and Dry friction \and System identification}

\section{Introduction}
\label{sec:intro}

Anthropomorphic hands with remote actuation are the standard platform for research on dexterous grasping and in-hand manipulation. The Shadow Dexterous Hand is the best known example: its motors sit in the forearm and drive the finger joints through tendons, and it has been used, among many other studies, to learn in-hand reorientation from simulation~\citep{openai2020dexterous}. Most of that work relies on rigid-body simulators in which each joint is driven by an ideal torque or position actuator~\citep{todorov2012mujoco,menagerie2022}. The transmission between motor and joint, gearhead, spool, elastic tendons, pulleys, and the coupling of the two distal joints to a single motor is either omitted or replaced by a joint-level stiffness and damping. Dry friction, which dominates the slow motion of tendon transmissions~\citep{palli2006tendon,agrawal2010cable}, is usually ignored. The result is a gap between simulation and hardware that grows exactly where dexterous manipulation needs accuracy: in slow, contact-rich motion and in holding.

A simple experiment shows how large this gap is. When the fingertip of the Shadow hand presses on an object, the motor that drives the two distal joints through one tendon pulls both joints with the same tendon force. On the real finger the middle joint then stops, held by static friction, while the distal joint keeps curling (Section~\ref{sec:press}). A model with frictionless joints distributes the same motion differently: the middle joint opens and the distal joint curls almost twice as far, and the contact force is less than two thirds of the measured one (Section~\ref{sec:ideal}). The posture of the finger in contact, and the force it applies, therefore depend on the transmission and its friction, not only on the commanded joint angles. Predicting them needs a model that contains both.

Closing that gap requires a model that keeps the physical structure of the transmission, so that each parameter means something and can be measured, and that remains energy-consistent when motors, tendons, links, contacts and friction are combined. Bond graphs~\citep{karnopp2012system,borutzky2010bond,mukherjee2006bond} meet both needs: every element exchanges power through explicit effort--flow pairs, causality analysis exposes algebraic loops and dependent states before simulation, and electrical, mechanical and contact sub-models connect without hand-written coupling terms. The authors have used bond graphs to model, control and diagnose legged~\citep{singh2019biped,singh2019fdi,soharu2019quadruped} and wheeled~\citep{singh2021navigation,singh2022obstacle} robots, a serial manipulator~\citep{singh2022manipulator} and underactuated balancing systems~\citep{kumar2021segway,kumar2022pendulum}. Bond graphs have also been used for human finger tendon systems~\citep{tigue2020bondgraph,king2015thesis,vaz2015extensor,uppal2022phalange} and for prosthetic fingers~\citep{korrapati2016prosthetic}, but, to the authors' knowledge, not for a commercial dexterous robot hand, and not with friction and contact validated on the hardware.

A second obstacle is identification. Dedicated test rigs with external torque sensors or motion capture~\citep{li2024identification} are not available in most labs that own such a hand, and a fully assembled hand cannot be taken apart to measure a single tendon. This paper shows that a useful, physically interpretable model can be identified from the hand's own sensors joint angles and the tendon strain gauges plus two inexpensive references: hanging weights and a kitchen scale.

\subsection{Contributions}
\label{sec:contrib}
The novelty of this work lies in a transmission-level, energy-consistent model of a commercial dexterous finger whose friction and contact behaviour are validated on the hardware with minimal equipment. Specifically:
\begin{enumerate}
\item \textbf{An energy-based model of a coupled tendon-driven finger with locking friction.} The bond graph covers three motor drives, elastic antagonistic tendons, the single tendon pair that drives the two distal joints together, a one-way stop between them, the dynamics of the three links with abduction, joint stops, gravity and fingertip contact (Section~\ref{sec:model}). Dry friction at every joint is a locking element made of a friction spring and a slip resistance, which reproduces the Dahl model~\citep{dahl1968solid}, holds a joint at rest and conserves energy; on the coupled joints it grows with the tendon force (Section~\ref{sec:friction}).
\item \textbf{Prediction of contact behaviour that frictionless-joint models miss.} Identified from free motion only, the model predicts that under fingertip contact the middle joint locks by static friction while the distal joint keeps curling, and predicts the contact force; a frictionless-joint version of the same model gets both wrong (Sections~\ref{sec:press} and~\ref{sec:ideal}).
\item \textbf{A low-cost, safety-supervised identification procedure.} Free motion at two speeds, hanging weights and a fingertip press on a kitchen scale need only the hand's built-in sensors; a supervisor stops any motion before the tendon effort limits, and recorded multi-move tests are replayed in the bond graph for identification (Sections~\ref{sec:protocol} and~\ref{sec:mfrf}).
\item \textbf{Calibration findings across three fingers.} The effort signals of nominally identical motors differ by up to 2.5 times in scale and can differ in sign, the strain-gauge zero drifts by \SIrange{50}{75}{\eu} between sessions, and friction during contact is about \SI{35}{\percent} above that in free motion; effort signals therefore cannot be used as forces without a per-motor calibration (Sections~\ref{sec:results} and~\ref{sec:mfrf}).
\end{enumerate}

\section{Related work}
\label{sec:related}

\paragraph{Tendon transmission models}
Tendon-sheath and cable-conduit transmissions have been modelled with lumped and distributed friction~\citep{palli2006tendon,palli2007thesis,agrawal2010cable}, and the dynamics of tendon-driven mechanisms with elastic tendons have been derived with Newton--Euler methods~\citep{lee2003tendon}. These models explain backlash, tension loss and hysteresis but usually address a single cable rather than a complete multi-joint finger. Hybrid approaches augment rigid-body dynamics with learned tendon models, for example for the AMBIDEX arm~\citep{choi2020ambidex}; they fit well but lose physical interpretability.

\paragraph{Identification of tendon-driven fingers}
Li et al.~\citep{li2024identification} identified and validated the dynamic model of a tendon-driven anthropomorphic finger on a dedicated test bench. The present work differs in three ways: the hand is a fully assembled commercial product that cannot be instrumented, the model is a bond graph that keeps the motor and tendon states explicit, and the validation includes contact with an external surface.

\paragraph{Bond graphs of fingers}
Bond graphs have modelled the human finger's tendon network: Tigue, King and Mascaro~\citep{tigue2020bondgraph,king2015thesis} simulated kinematics and contact forces of a finger tendon system and validated it on a robotic finger, reporting joint angle errors below \SI{6}{\degree} and contact force magnitude errors of about \SI{12}{\percent}; Vaz and co-workers modelled the extensor mechanism~\citep{vaz2015extensor} and muscle--tendon actuation of a phalange~\citep{uppal2022phalange}; Korrapati et al.~\citep{korrapati2016prosthetic} built a bond graph of a tendon-driven prosthetic finger for motion and impedance control in SYMBOLS. None of these includes dry friction, which is the dominant effect in the hand studied here.

\paragraph{Bond graphs of robots}
A biped robot was modelled for obstacle avoidance~\citep{singh2019biped}, and its bond graph was used for fault detection, isolation and reconfiguration of the locomotion~\citep{singh2019fdi}; planar quadruped gaits were compared for energy efficiency~\citep{soharu2019quadruped}. Four-wheel mobile robot models were combined with ROS navigation~\citep{singh2021navigation} and with vision-based obstacle avoidance~\citep{singh2022obstacle}. A 4-DOF manipulator was tracked along trajectories with a bond graph controller~\citep{singh2022manipulator}, an inverted pendulum and a Segway were stabilised with controllers designed on their bond graphs~\citep{kumar2022pendulum,kumar2021segway}, and multi-body machinery such as an in-line engine was modelled~\citep{singh2020engine}. Those models used rigid or ideal transmissions and viscous losses. The present work extends the approach to an elastic, coupled tendon transmission with dry friction and contact, validated on hardware.

\paragraph{Friction models}
Dry friction with pre-sliding behaviour is commonly described by the Dahl~\citep{dahl1968solid}, LuGre~\citep{canudas1995lugre} or generalised Maxwell-slip~\citep{albender2005gms} models; see~\citep{armstrong1994survey} for a survey. This paper realises the Dahl model directly with bond-graph elements, which keeps the friction energy explicit, and uses the measurements to show where a single-state model stops being sufficient.

\section{The finger and its physical model}
\label{sec:hand}

\begin{figure}[!t]
\centering
\includegraphics[width=0.78\textwidth]{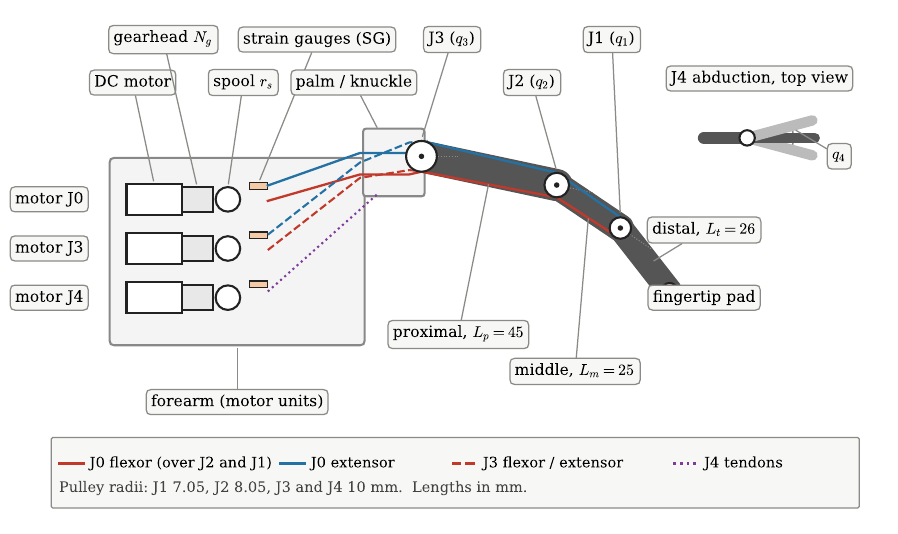}
\caption{Schematic of one finger of the Shadow Dexterous Hand (side view) with its three forearm motor units: DC motor, gearhead ($N_g$), spool ($r_s$) and tendon strain gauges (SG). The J0 tendon pair runs over the pulleys of J2 and J1; J3 and J4 have their own tendon pairs. Inset: abduction J4 seen from above.}
\label{fig:schem}
\end{figure}

Each finger of the Shadow Dexterous Hand~E~\citep{shadow2024spec} has four joints (Fig.~\ref{fig:schem}): abduction J4 at the knuckle, flexion J3 of the proximal link, and the two distal flexion joints J2 and J1. Three motors in the forearm drive each finger through antagonistic tendon pairs. Motor J3 drives J3, motor J4 drives J4, and motor J0 drives a single tendon pair that runs over the pulleys of both J2 and J1, so that the tendon displacement sets the sum $q_1+q_2$ but not the split between the two joints. The split is decided by the joint torques and friction; in the real hand a one-way coupling prevents J1 from bending further than J2. Each joint angle is measured by a Hall-effect sensor, and each motor unit reports a tendon effort signal from strain gauges, in uncalibrated units (written \si{\eu} below). The hand is controlled through ROS with a position controller per motor running on the effort loop.

\begin{figure}[!t]
\centering

\begin{subfigure}[b]{0.40\textwidth}\centering\includegraphics[width=\textwidth]{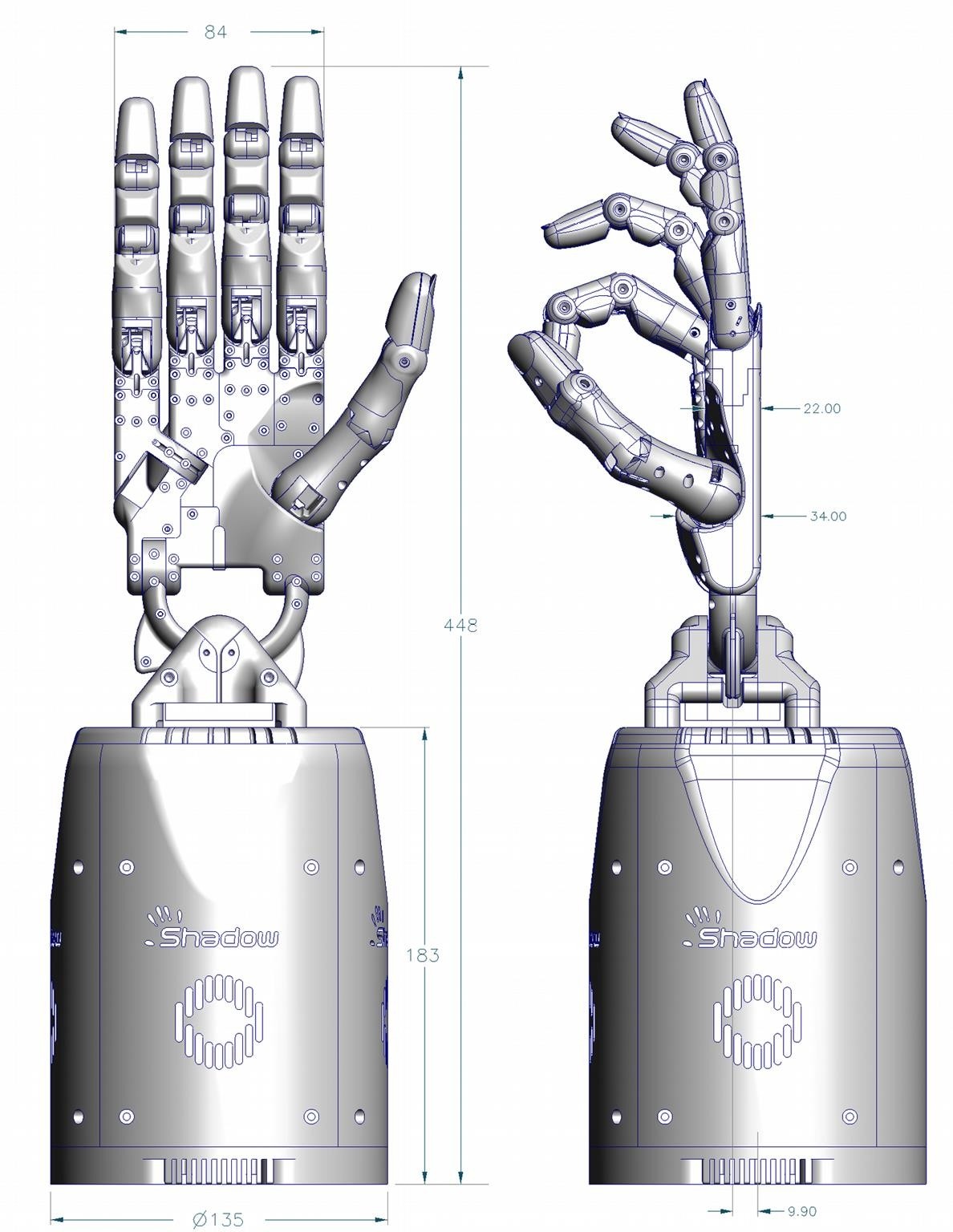}\caption{}\end{subfigure}\hfill
\begin{subfigure}[b]{0.6\textwidth}\centering\includegraphics[width=\textwidth]{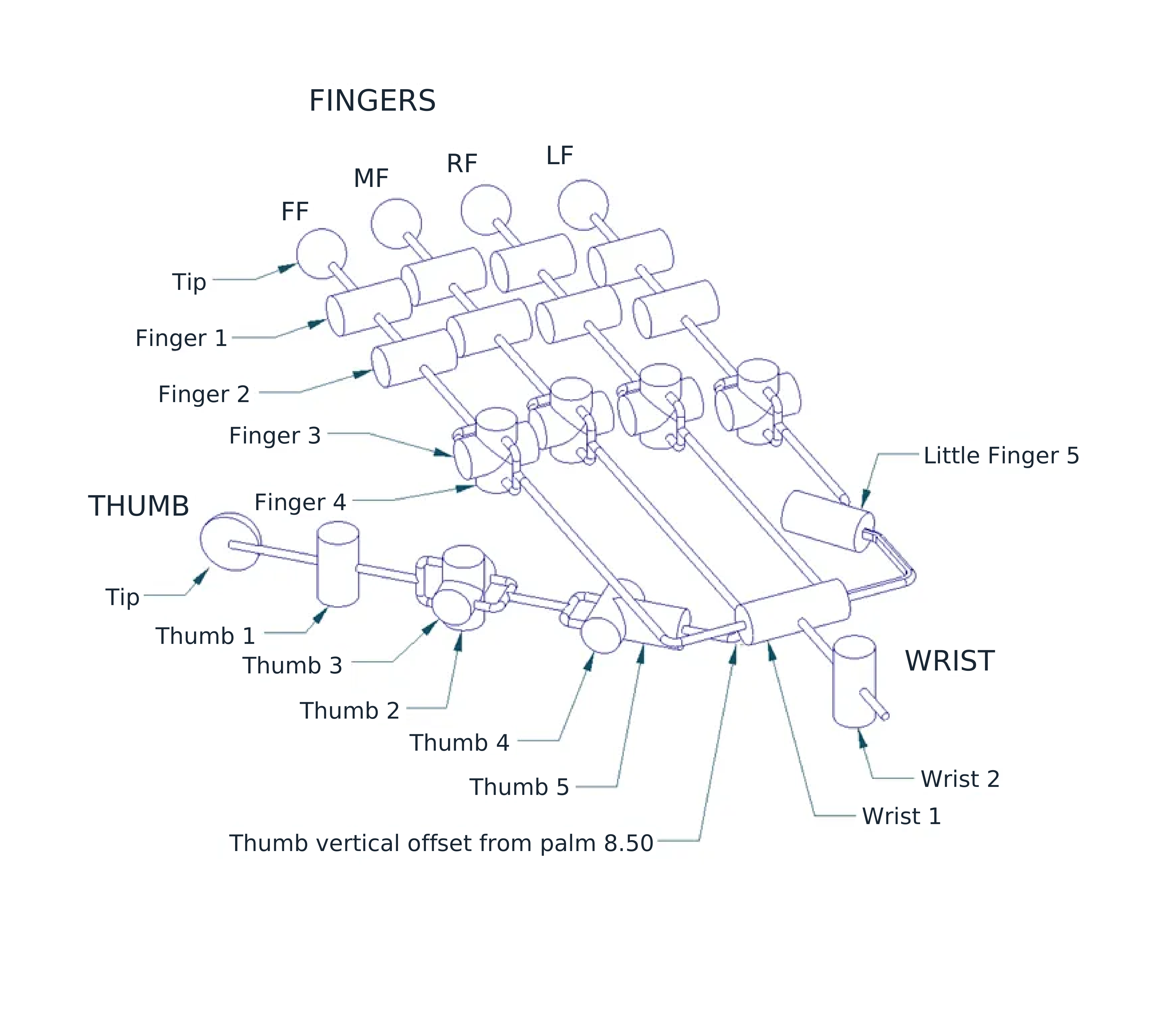}\caption{}\end{subfigure}\hfill
\begin{subfigure}[b]{0.3\textwidth}\centering\includegraphics[width=\textwidth]{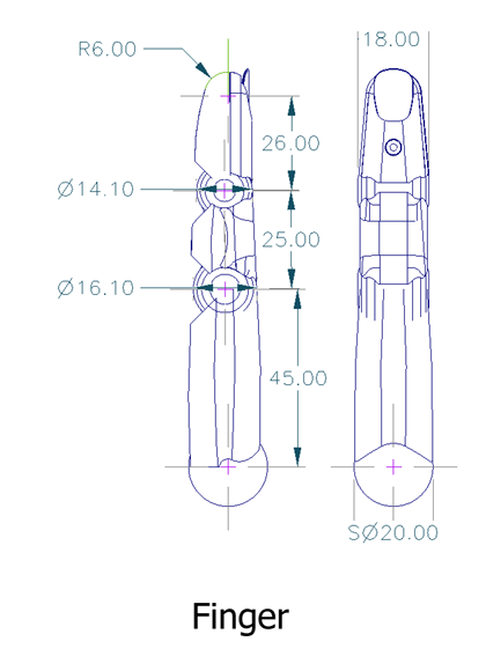}\caption{}\end{subfigure}
\caption{The Shadow Dexterous Hand~E. (a) Main dimensions in mm. (b) Joint structure: each finger (FF, MF, RF, LF) has the joints Finger~1 to Finger~4 (J1--J4 in this paper); the little finger has an extra palm joint. (c) Finger dimensions in mm: link lengths 45, 25 and 26~mm and the J2 and J1 pulley diameters of 16.10 and 14.10~mm used in the model. Reproduced from the manufacturer's technical specification~\citep{shadow2024spec}. }
\label{fig:spechand}\label{fig:speckin}
\end{figure}

The hand and its kinematic structure are shown in Fig.~\ref{fig:spechand}. According to the specification, the joints are measured by Hall-effect sensors with a typical resolution of \SI{0.2}{\degree}, the tendon force sensors have a resolution of about \SI{30}{\milli\newton} and are zeroed but not calibrated, the torque loop runs at \SI{5}{\kilo\hertz} inside each motor unit and the position loop at \SI{1}{\kilo\hertz} on the host, and the hand can hold up to \SI{5}{\kilo\gram} in a power grasp~\citep{shadow2024spec}. The distal joints are coupled so that the middle joint angle is always at least the distal joint angle; the J1 and J2 ranges are \SIrange{0}{90}{\degree}, J3 \SIrange{-15}{90}{\degree} and J4 \SI{\pm 20}{\degree}.

Figure~\ref{fig:schem} shows the physical model used in this paper. Each motor unit is a DC motor with a gearhead and a spool that pulls a pair of antagonistic tendons; strain gauges on the tendon path give the effort signal. The J3 and J4 tendons end on single pulleys, while the J0 tendons pass over the J2 pulley and end on the J1 pulley, which creates the coupling. The links are rigid, the tendons are elastic, and every joint has dry friction and a position-dependent passive torque.

The tests in this paper use a left hand with the forearm vertical and the fingers pointing up (Fig.~\ref{fig:setup}). The first finger (\FF) was characterised first; the middle (\MF) and ring (\RF) fingers follow in Section~\ref{sec:mfrf}.

\section{Bond graph model}
\label{sec:model}

\begin{figure}[!t]
\centering
\includegraphics[width=1\textwidth]{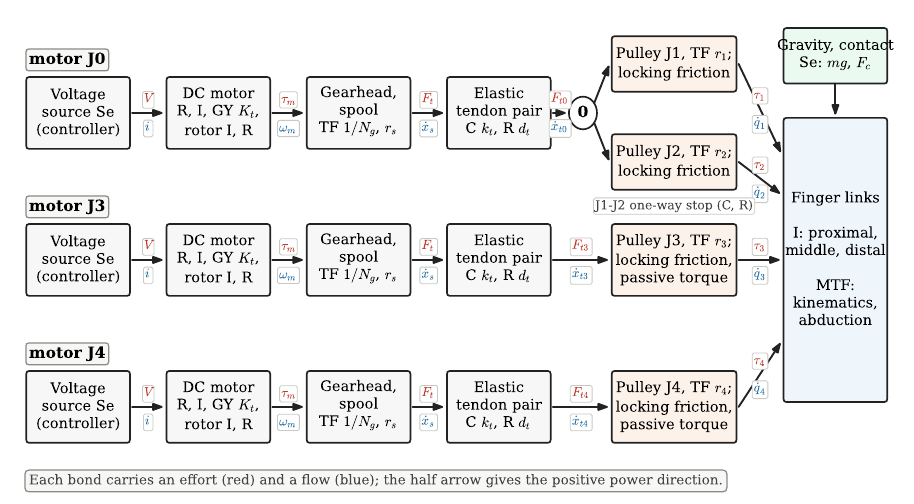}
\caption{Word bond graph of the finger: three motor drives, each from the voltage source to the joint pulley, coupled through the link dynamics. The J0 tendon force is shared by J1 and J2 at a 0-junction.}
\label{fig:wordbg}
\end{figure}

Figure~\ref{fig:wordbg} gives the word bond graph: the structure of the model before the elements are filled in. Each motor drive is a chain of sub-models from the voltage source to the joint pulley, and each bond carries an effort--flow pair whose product is the power exchanged: voltage and current, motor torque and speed, tendon force and velocity, joint torque and joint rate. The three chains meet in the link dynamics, which also receive gravity and the fingertip contact. The J0 chain ends in a 0-junction that applies the same tendon force to the J1 and J2 pulleys.

\begin{sidewaysfigure}
\centering
\includegraphics[width=\textheight,height=0.9\textwidth,keepaspectratio]{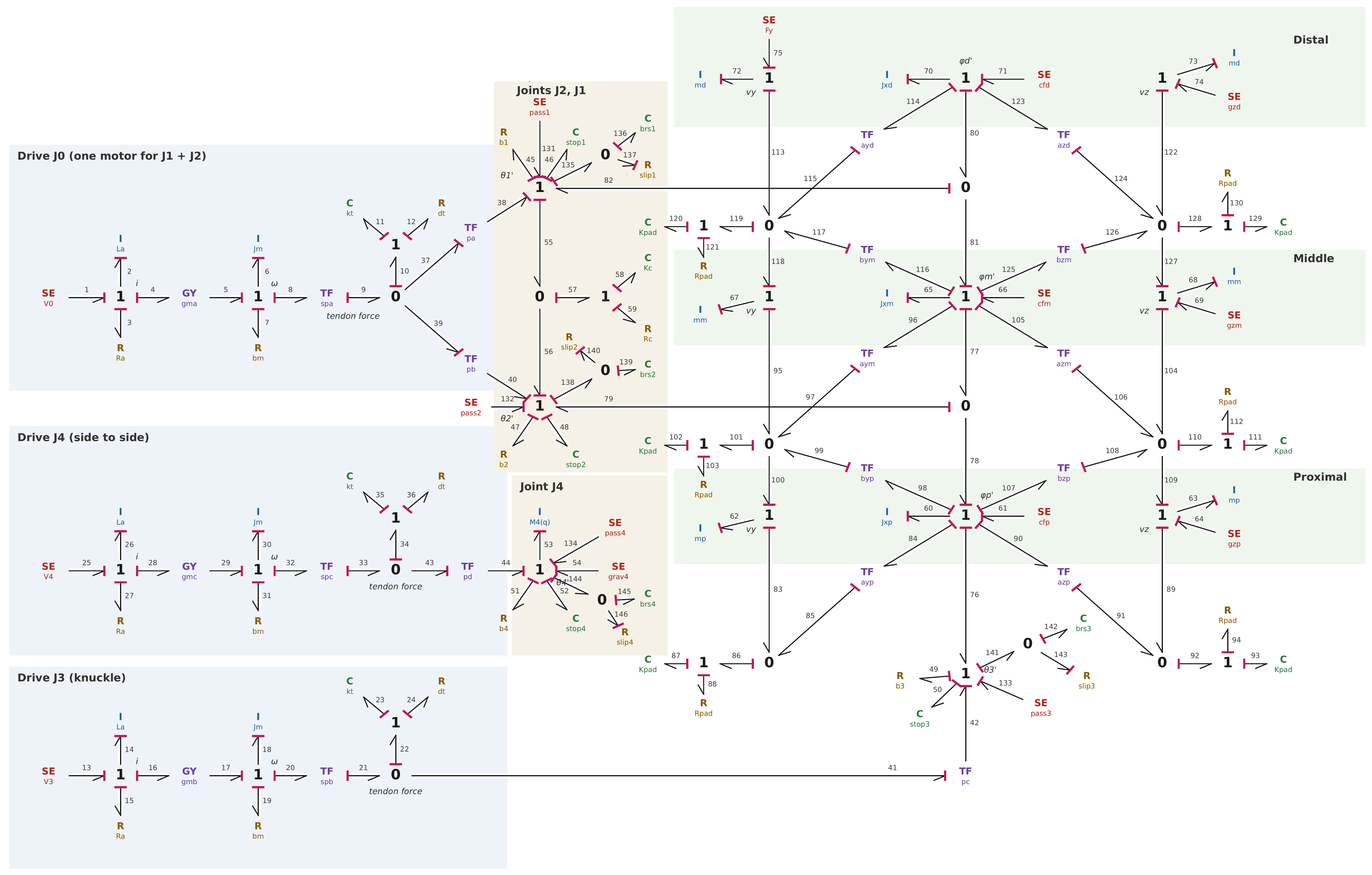}
\caption{Bond graph of one finger of the Shadow Dexterous Hand: three motor drives (left), elastic tendons and pulleys, the coupled J1/J2 transmission with one-way stop, locking friction at each joint, and the spatial link dynamics with gravity and fingertip contact (right).}
\label{fig:bg}
\end{sidewaysfigure}

Figure~\ref{fig:bg} shows the complete bond graph. It has 146 bonds and, after causality assignment, 34 independent energy states with integral causality throughout. The sub-models are described from the motor to the fingertip and drawn separately in Figs.~\ref{fig:submotor}--\ref{fig:subjoint}. In these figures each bond keeps its number from Fig.~\ref{fig:bg}, the half arrow gives the positive power direction, and the red causal stroke marks the end towards which the effort acts. Bonds to parts drawn in another panel end in a short labelled stub; a dashed stub stands for several such bonds.

\subsection{Motor drives}
Each motor is a voltage source $V$ (saturated at the nominal \SI{18}{\volt}) feeding an armature with inductance $L_a$ and resistance $R_a$, a gyrator with torque constant $K_t$, a rotor inertia $J_m$ with drag $B_m$, a gearhead (TF, ratio $N_g$) and a spool of effective radius $r_s$:
\begin{equation}
\begin{aligned}
L_a \dot{i} &= V - R_a i - K_t \omega_m,\\
J_m \dot{\omega}_m &= K_t i - B_m \omega_m - \frac{r_s}{N_g} F_t ,
\end{aligned}
\label{eq:motor}
\end{equation}
where $F_t$ is the tendon force. The motor parameters are from the manufacturer's data; $r_s$ is set so that the rated stall torque produces the rated tendon force (Table~\ref{tab:par}). The hand's own position controller is represented by a proportional law with feed-forward, $V = K_g(q_\text{ref}-q) + V_\text{ff}$, saturated at $\pm V_\text{max}$; Section~\ref{sec:limits} discusses this simplification.

\begin{figure}[!t]
\centering
\includegraphics[width=0.7\textwidth]{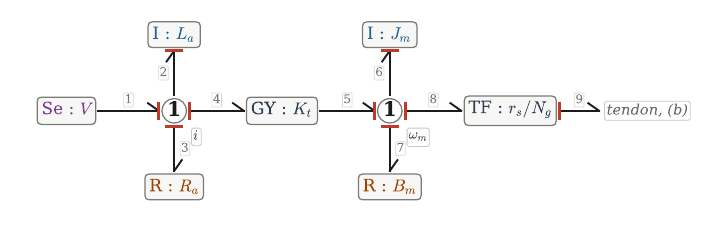}
\caption{Sub-model of a motor drive (motor J0 shown; J3 and J4 are identical): voltage source, armature ($L_a$, $R_a$), gyrator $K_t$, rotor ($J_m$, $B_m$), and gearhead with spool as one transformer $r_s/N_g$ that outputs the tendon velocity.}
\label{fig:submotor}
\end{figure}

Figure~\ref{fig:submotor} shows the sub-model. The two 1-junctions carry the armature current $i$ and the rotor speed $\omega_m$; the inductance and the rotor inertia are in integral causality and give the two states of each drive, and the gyrator converts current into motor torque and speed into back-EMF.

\subsection{Tendons and the coupled distal joints}
Each antagonistic tendon pair is a C element (stiffness $k_t$) and an R element (damping $d_t$) sharing one 1-junction, which is attached to a 0-junction that carries the tendon force between the spool velocity $r_s\omega_m/N_g$ and the joint-side tendon velocity. For J3 and J4 the joint side is one pulley TF of radius $r_j$. For motor J0 the tendon passes over both distal pulleys, so the joint-side velocity is
\begin{equation}
\dot{x}_{t,0} = r_1 \dot{q}_1 + r_2 \dot{q}_2,
\qquad \tau_1 = r_1 F_{t,0}, \quad \tau_2 = r_2 F_{t,0},
\label{eq:coupling}
\end{equation}
realised by a 0-junction that carries the common tendon force to the two pulley TFs and sums their velocities. The same tendon force acts on both joints; the split of motion follows from the joint dynamics. A one-way C--R pair, active only when $q_1>q_2$, represents the stop that keeps J1 from bending past J2.

\begin{figure}[!t]
\centering
\includegraphics[width=0.7\textwidth]{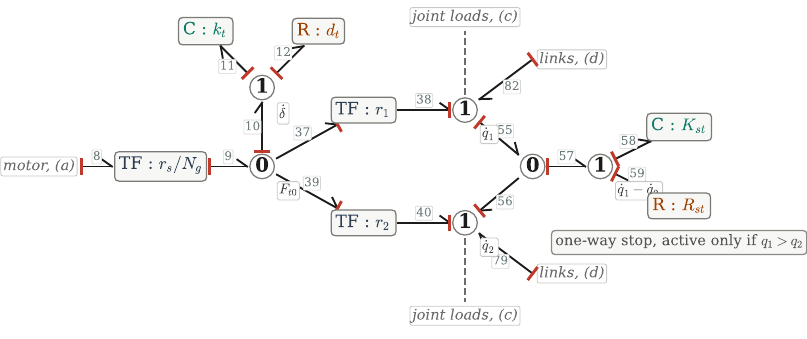}
\caption{Sub-model of the J0 tendon and the coupled distal joints: elastic tendon pair ($k_t$, $d_t$), the 0-junction that shares the tendon force $F_{t0}$ between the J1 and J2 pulleys ($r_1$, $r_2$), and the one-way stop ($K_{st}$, $R_{st}$) acting on $\dot q_1-\dot q_2$.}
\label{fig:subtendon}
\end{figure}

Figure~\ref{fig:subtendon} shows this part of the graph. The 0-junction of tendon force $F_{t0}$ joins four bonds: the spool, the tendon stretch $\dot\delta$ (1-junction with $k_t$ and $d_t$) and the two pulleys. Because the C element sets the force, the two joint 1-junctions receive their torques from the same state, and their rates follow from the link inertias. The relative rate $\dot q_1-\dot q_2$ is formed by a second 0-junction and loads the one-way stop.

\subsection{Link dynamics, contact and gravity}
The three links (proximal, middle, distal) are rigid bodies with mass, centre of mass and principal inertias. Their absolute flexion angles $\phi_p=q_3$, $\phi_m=q_3+q_2$, $\phi_d=q_3+q_2+q_1$ and the abduction $q_4$ are linked by modulated transformers (MTF) whose moduli are the configuration-dependent lever arms. The joints themselves are stiff C--R pads ($K_\text{pad}$, $R_\text{pad}$) rather than kinematic constraints, which keeps all states in integral causality. Centrifugal and gravity terms enter as modulated effort sources. Joint limits are one-sided C elements with stiffness $K_s$.

A fingertip contact with a compliant block (a sponge on a kitchen scale in the experiments) is modelled as a one-sided spring. With the wrist tilt $w_r$, the height of the fingertip above the J3 axis is
\begin{equation}
\begin{aligned}
h_\text{tip} ={}& -\big(L_p\sin\phi_p + L_m\sin\phi_m + L_t\sin\phi_d\big)\sin w_r\\
 &+ \big(L_p\cos\phi_p + L_m\cos\phi_m + L_t\cos\phi_d\big)\cos w_r ,
\end{aligned}
\end{equation}
and the contact force is $F_c = k_b\,(h_b-h_\text{tip})$ when positive and zero otherwise, acting vertically. It is mapped into the distal link frame and enters the link dynamics through the same MTFs as gravity.

\begin{figure}[!t]
\centering
\begin{subfigure}[b]{0.75\textwidth}\centering
\includegraphics[width=\textwidth]{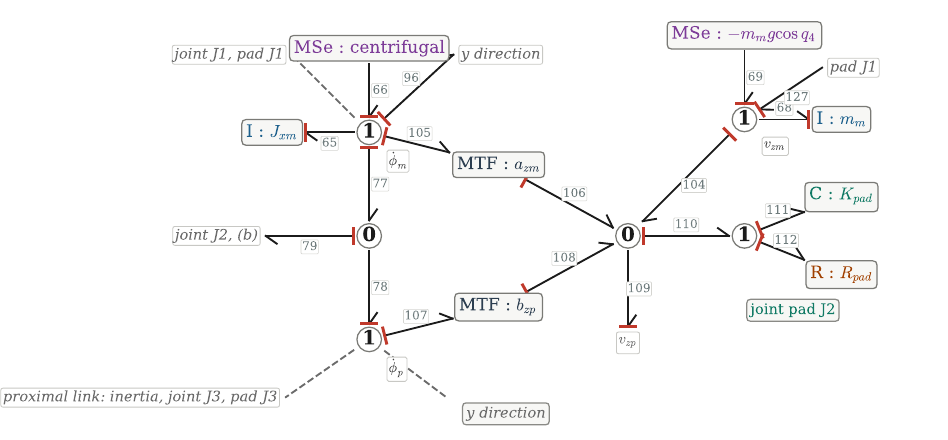}
\caption{}\label{fig:sublinks}\end{subfigure}

\vspace{4pt}
\begin{subfigure}[b]{0.75\textwidth}\centering
\includegraphics[width=\textwidth]{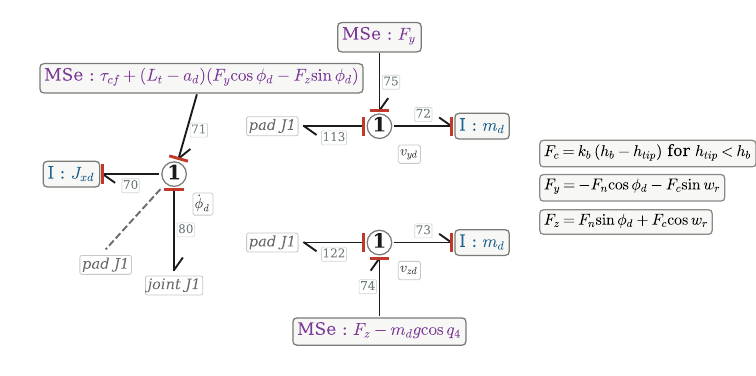}
\caption{}\label{fig:subcontact}\end{subfigure}
\caption{Sub-models of the link dynamics. (a) Middle link and the joint pad J2 between it and the proximal link, direction along the link with gravity; the normal direction has the same structure. (b) Distal link with gravity and the fingertip contact forces $F_y$, $F_z$ (sponge force $F_c$ and optional pad force $F_n$) as modulated effort sources.}
\label{fig:sublinkfig}
\end{figure}

Figure~\ref{fig:sublinks} shows the structure for the middle link and the joint pad between it and the proximal link, in the direction along the link (the direction normal to it has the same structure). Each link has a 1-junction for its absolute angular rate with its rotational inertia, and 1-junctions for the velocity of its centre of mass with its mass. MTFs with configuration-dependent moduli map the angular rates to the velocities of the joint point on each link; a 0-junction takes their difference, which deflects the stiff pad. The joint rate $\dot q_2=\dot\phi_m-\dot\phi_p$ is formed at a 0-junction between the two link rates and connects to the tendon side (Fig.~\ref{fig:subtendon}). Gravity, the centrifugal terms and, on the distal link, the contact force are modulated effort sources (Fig.~\ref{fig:subcontact}).

\subsection{Passive joint torque}
The skin, the tendon routing and the antagonistic pretension produce a position-dependent passive torque at each joint, identified as an affine law $\tau_{p,j} = -e_j r_j (p_{z,j} + p_{s,j} q_j)$, where $e_j$ is the effort scale (N per \si{\eu}) of the motor that drives joint $j$. It enters each joint 1-junction as a modulated effort source, together with the viscous joint damping $b_j$, the end stops $K_s$ and the locking friction, as shown for J3 in Fig.~\ref{fig:subjoint}.

\subsection{Model verification}
The bond graph was entered in SYMBOLS~Shakti (BondPad), which assigns causality, derives the state equations and simulates them with its stiff solver. As a check of the model structure, the power balance (input power minus dissipated power minus rate of change of stored energy) integrated over a full test closes to about \SI{3e-11}{\joule}: the junction structure and the friction elements neither create nor lose energy. The model is then validated only against the sensor readings of the real hand (Sections~\ref{sec:results} and~\ref{sec:mfrf}).

\section{Locking friction in the bond graph}
\label{sec:friction}

\begin{figure}[!t]
\centering
\includegraphics[width=0.7\textwidth]{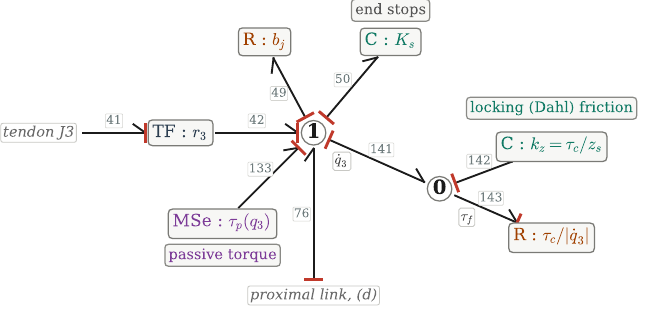}
\caption{Sub-model of the loads on a joint (J3 shown): pulley transformer from the tendon, viscous damping $b_j$, end stops $K_s$, passive torque $\tau_p(q_3)$ and the locking friction: a 0-junction carrying the friction torque $\tau_f$, with the friction spring $k_z$ and the slip resistance $\tau_c/|\dot q_3|$.}
\label{fig:subjoint}
\end{figure}

Dry friction at each joint (Fig.~\ref{fig:subjoint}) is a 0-junction carrying the friction torque $\tau_f$, with a C element (friction spring, deflection $z$, stiffness $k_z$) and an R element (slip) whose resistance depends on the joint rate $\dot q$:
\begin{equation}
\tau_f = k_z z, \qquad
\dot{q} = \dot{z} + s, \qquad
s = \frac{|\dot q|}{\tau_c}\,\tau_f ,
\qquad k_z = \frac{\tau_c}{z_s}.
\end{equation}
Eliminating the slip rate $s$ gives
\begin{equation}
\dot{\tau}_f = k_z\,\dot q\left(1 - \frac{\tau_f}{\tau_c}\operatorname{sgn}\dot q\right),
\label{eq:dahl}
\end{equation}
which is the Dahl model~\citep{dahl1968solid} with unit exponent: the friction torque rises with deflection $z_s$ to the slip level $\tau_c$ and stays bounded by it. At rest the friction spring holds the joint, so a joint under a torque below $\tau_c$ stays still without the chatter of a switched Coulomb law. The slip resistance is regularised as $\tau_c/\sqrt{\dot q^2+\epsilon}$ with $\epsilon=10^{-12}$.

Two choices keep the model energy-consistent. First, $k_z$ is constant: when the slip level depends on the state, only the slip element changes, not the spring. An earlier version in which the spring stiffness itself varied with load gave a power-balance residual of \SI{3e-4}{\joule}; the present form closes to \SI{3e-11}{\joule}. Second, for J1 and J2 the slip level grows with the tendon force of motor J0,
\begin{equation}
\tau_{c,j} = e_a r_j f_{r,j} + \mu_f\, r_j\, |F_{t,0}|, \qquad j=1,2,
\label{eq:loadfric}
\end{equation}
with $f_{r,j}$ the unloaded friction in effort units and $\mu_f$ the growth per newton of tendon force, identified from the weight test (Section~\ref{sec:weight}).

\section{Identification and validation protocol}
\label{sec:protocol}

\subsection{Safety supervisor}
All tests run the real hand through a script that defaults to a dry run, requires the operator to type a confirmation before any motion, checks before starting that the neighbouring fingers are straight and the abduction is near zero, and stops and holds the finger (Ctrl+C or automatic) if any tendon effort exceeds a per-joint limit below the driver's own torque limit (Section~\ref{sec:mfrf}). In the press test the ramp turns back as soon as the next step could exceed the limit. Clearances were checked first on a geometric model of the left hand: the middle and ring fingers cannot abduct with their neighbours straight (overlap at \SI{5}{\degree}), so their abduction is only tested with J3 at \SI{75}{\degree}, J1+J2 at \SI{20}{\degree} and at most \SI{\pm 8}{\degree}, which leaves at least \SI{4.3}{\milli\metre} (Section~\ref{sec:mfrf}); the free radius under the fingertip for a hanging weight is \SIrange{26}{35}{\milli\metre} for all three fingers.

\subsection{Test 1: free motion at two speeds}
The finger moves from straight to J0 $=\SI{120}{\degree}$ (sum of J1 and J2), J3 $=\SI{60}{\degree}$ and J4 $=\SI{-15}{\degree}$, holds, and returns. The \emph{slow} test (commanded move time \SI{4}{\second}, three repeats) is used for fitting the friction, passive torque and friction-spring parameters; the \emph{medium} test (\SI{2}{\second}, three repeats) is not used for fitting and serves as an independent validation.

\subsection{Test 2: hanging weights}
\begin{figure}[!t]
\centering
\begin{subfigure}[b]{0.32\textwidth}\centering
\includegraphics[width=\textwidth]{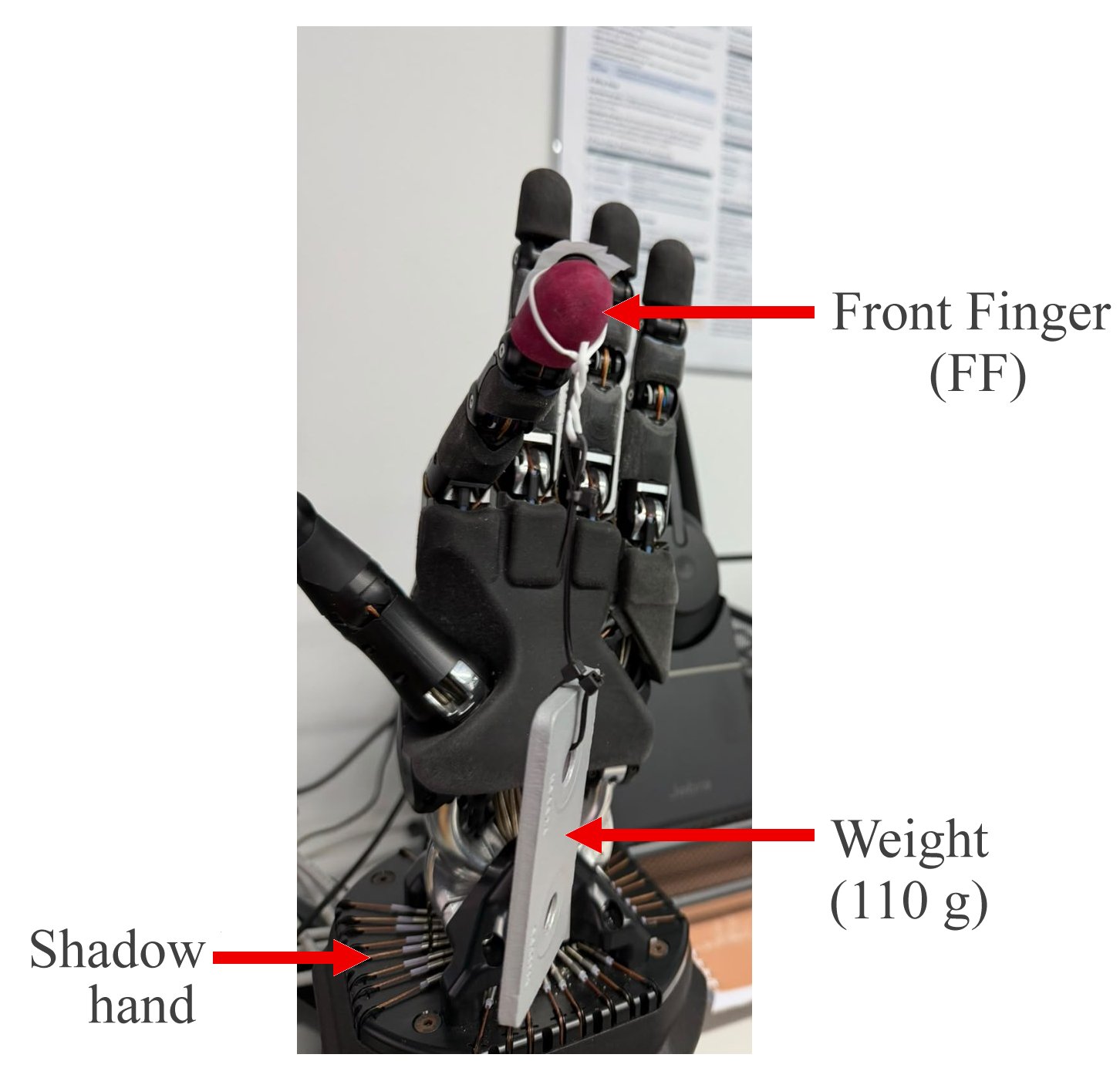}
\caption{}\end{subfigure}\hfill
\begin{subfigure}[b]{0.32\textwidth}\centering
\includegraphics[width=\textwidth]{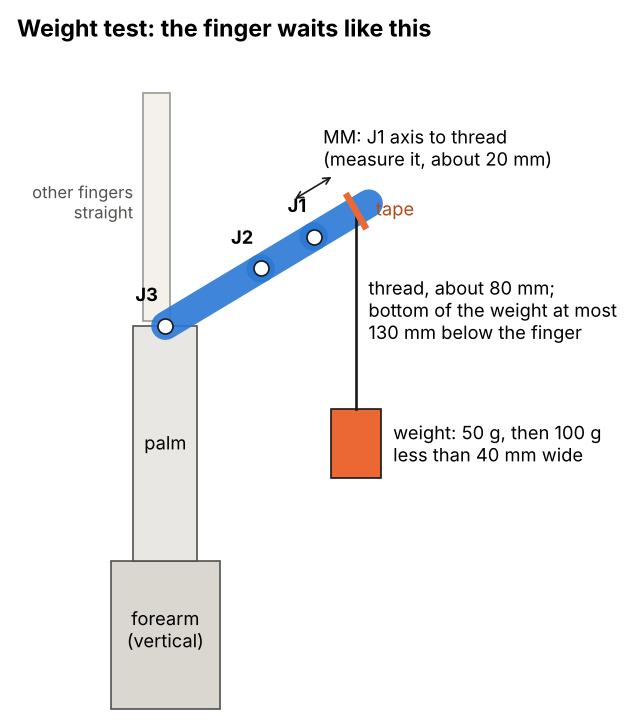}
\caption{}\end{subfigure}

\vspace{6pt}
\begin{subfigure}[b]{0.15\textwidth}\includegraphics[width=\textwidth]{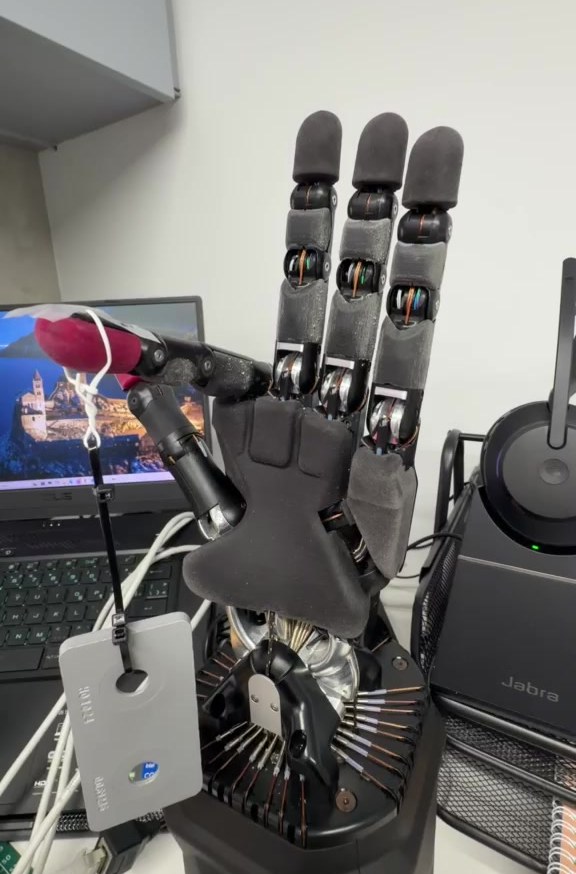}\caption{$t=\SI{1}{\second}$}\end{subfigure}\hfill
\begin{subfigure}[b]{0.15\textwidth}\includegraphics[width=\textwidth]{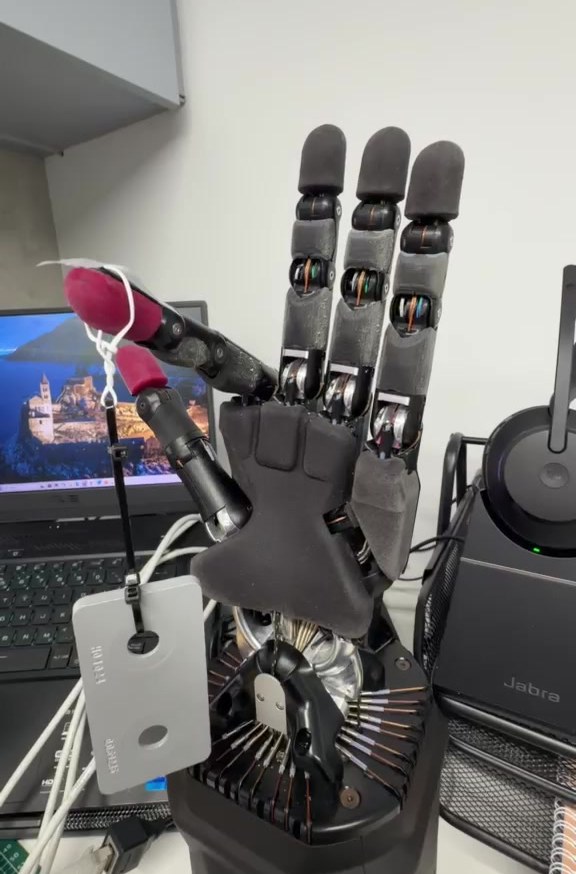}\caption{$t=\SI{3}{\second}$}\end{subfigure}\hfill
\begin{subfigure}[b]{0.15\textwidth}\includegraphics[width=\textwidth]{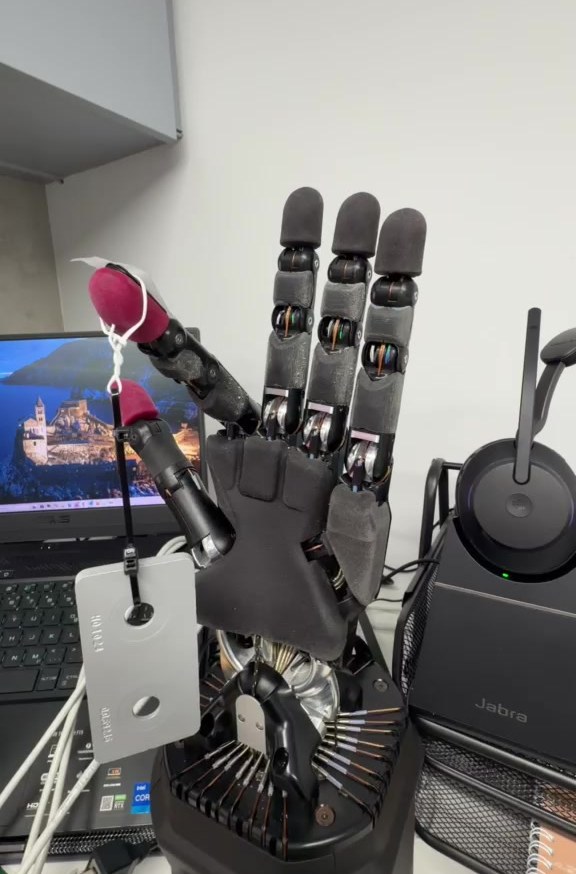}\caption{$t=\SI{7}{\second}$}\end{subfigure}\hfill

\caption{Experimental setup of the hanging-weight test on the left Shadow Dexterous Hand, forearm vertical, controlled through ROS. (a) A known weight hangs by a thread tied to the distal link of the first finger; the other fingers and the thumb stay clear. (b) Test geometry: the thread distance from J1 sets the lever arm of the known load. (c)--(f) Frames from a video of one sweep with the weight attached: the first finger bends and straightens while the joint angles and tendon efforts are logged.}
\label{fig:setup}
\end{figure}

A thread tied to the distal link at a measured distance from J1 carries \SIlist{0;50;110}{\gram} (Fig.~\ref{fig:setup}). J3 and the coupled J0 are swept slowly while the effort is logged. The change of effort between the loaded and the unloaded run, against the known gravity torque of the weight about the moving joint, gives the torque per effort unit for each motor without knowing the pulley radius. Friction appears as the gap between bending and straightening. Because the strain-gauge zero drifts between sessions, only the unloaded run recorded before the first weight in the same session is used as the baseline.

\subsection{Test 3: fingertip press}
\begin{figure}[!t]
\centering
\begin{subfigure}[b]{0.23\textwidth}\includegraphics[width=\textwidth]{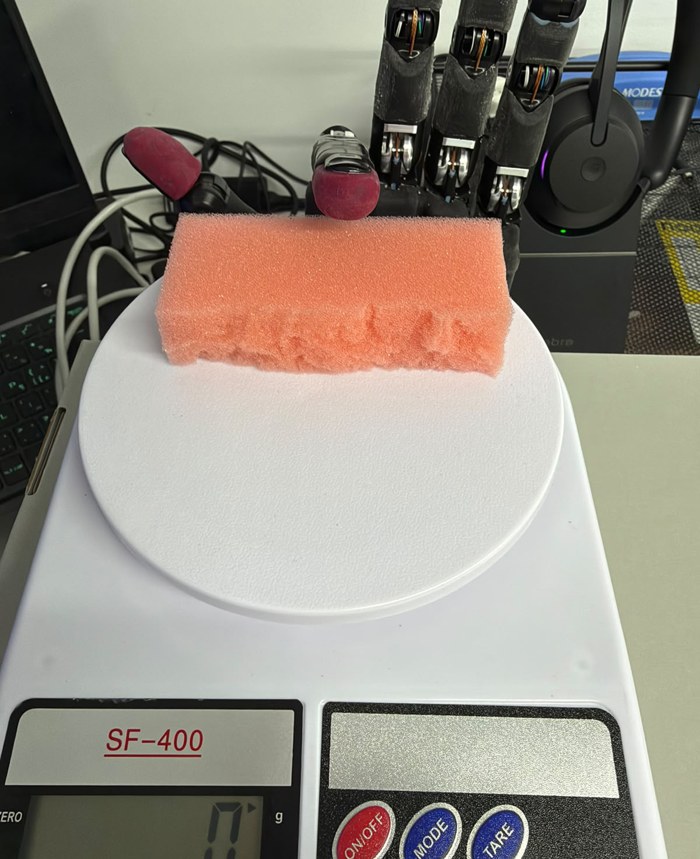}\caption{\SI{0}{\gram}}\end{subfigure}\hfill
\begin{subfigure}[b]{0.23\textwidth}\includegraphics[width=\textwidth]{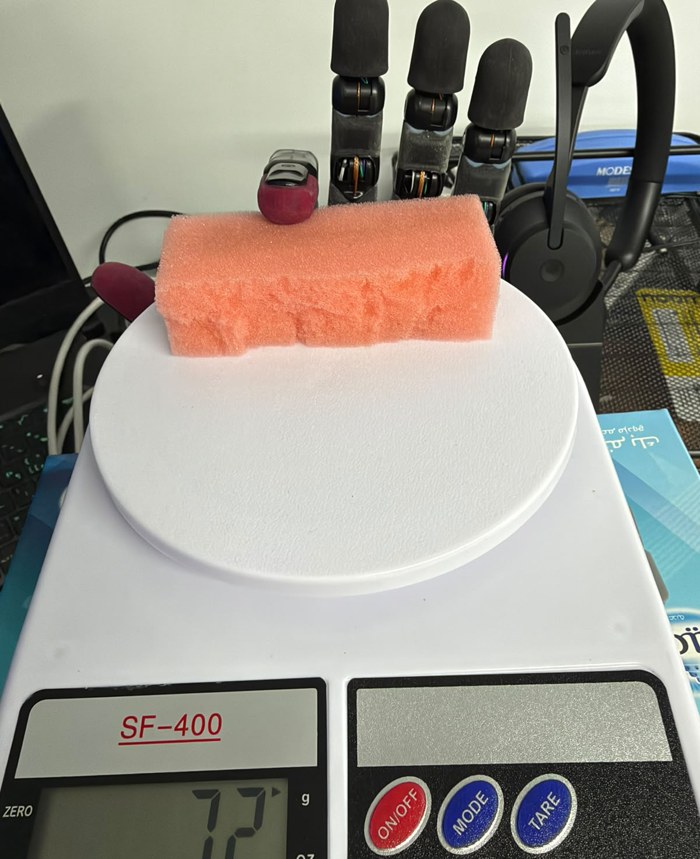}\caption{\SI{72}{\gram}}\end{subfigure}\hfill
\begin{subfigure}[b]{0.23\textwidth}\includegraphics[width=\textwidth]{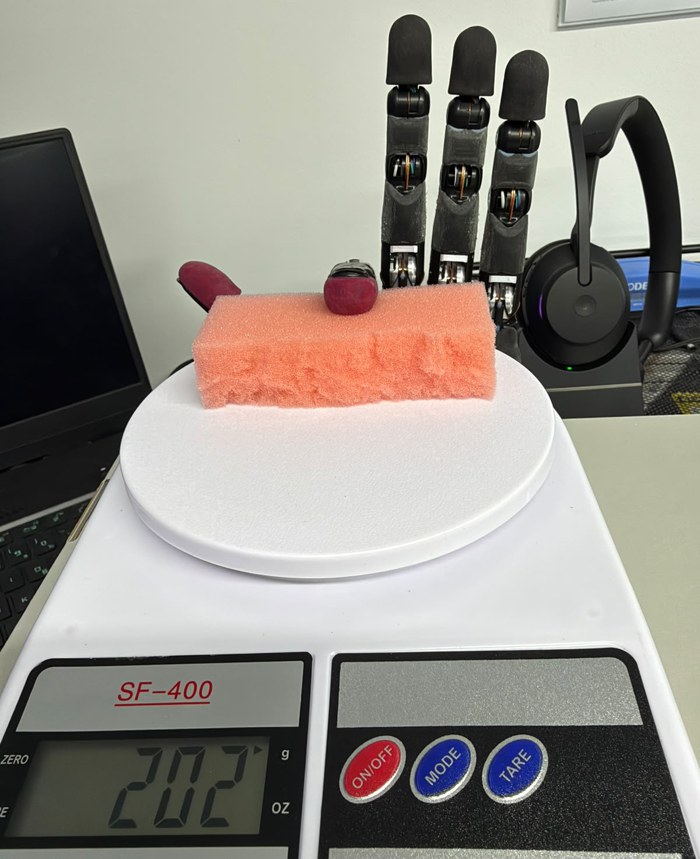}\caption{\SI{202}{\gram}}\end{subfigure}\hfill
\begin{subfigure}[b]{0.23\textwidth}\includegraphics[width=\textwidth]{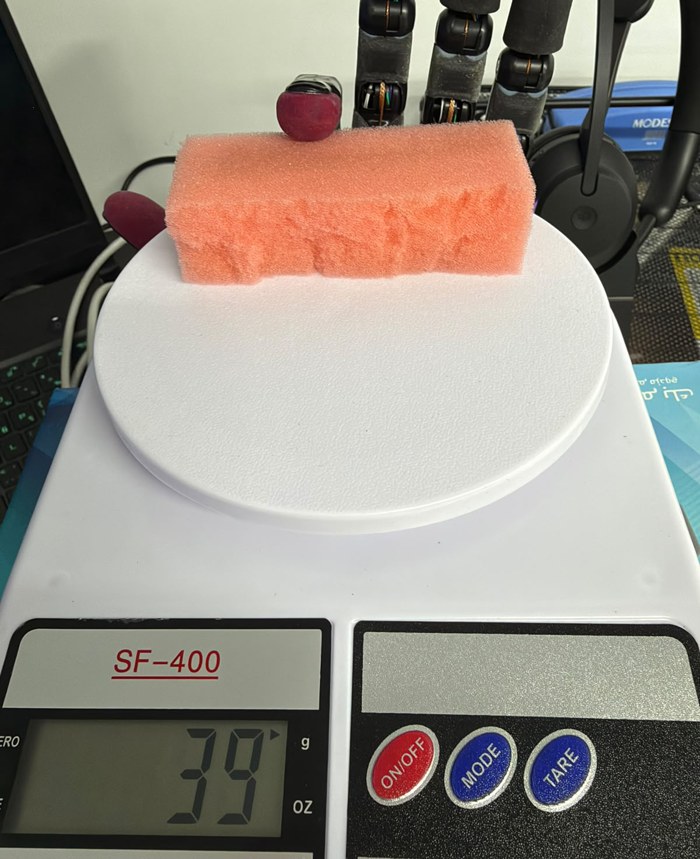}\caption{\SI{39}{\gram}}\end{subfigure}
\caption{Fingertip press experiment on the real hand: the first-finger pad presses on a foam block on a kitchen scale. The photos show four moments of the press, with the scale reading under each; the peak reading was \SI{217}{\gram}.}
\label{fig:pressseq}
\end{figure}

The fingertip presses on a foam block on a kitchen scale (Fig.~\ref{fig:pressseq}). The finger starts at J3 $=\SI{45}{\degree}$ and J2 $=\SI{50}{\degree}$ so that the pad, and nothing else, touches the block; the J0 target is then ramped up in small steps and back, and the scale reading is filmed and synchronised with the logs. The test gives the effort-to-force relation under contact, the friction during contact, and the way the two coupled joints share the motion when the tip is blocked.

\subsection{Fitting}
The friction levels $f_{r,j}$, the passive-torque coefficients $p_{z,j},p_{s,j}$ and the friction-spring deflections $z_{s,j}$ were fitted to the slow runs by nonlinear least squares on the joint angles and the effort signals, with the effort scales fixed from the weight test. All other parameters come from the manufacturer's data or from geometry (Table~\ref{tab:par}).

\begin{table}[!t]
\centering
\caption{Main parameters of the first-finger model. Source: M manufacturer data, G geometry, W weight test, R fitted to the slow runs, A assumed.}
\label{tab:par}
\small
\begin{tabular}{llll}
\toprule
Parameter & Symbol & Value & Source\\
\midrule
Armature resistance / inductance & $R_a$, $L_a$ & \SI{22.1}{\ohm}, \SI{0.75}{\milli\henry} & M\\
Torque constant & $K_t$ & \SI{12.7}{\milli\newton\metre\per\ampere} & M\\
Rotor inertia & $J_m$ & \SI{0.544}{\gram\centi\metre\squared} & M\\
Gear ratio & $N_g$ & 131 & M\\
Spool radius & $r_s$ & \SI{5.55}{\milli\metre} & M\\
Tendon stiffness / damping & $k_t$, $d_t$ & \SI{20}{\kilo\newton\per\metre}, \SI{20}{\newton\second\per\metre} & A\\
Pulley radii J1, J2, J3, J4 & $r_j$ & 7.05, 8.05, 10, \SI{10}{\milli\metre} & G\\
Link lengths & $L_p,L_m,L_t$ & 45, 25, \SI{26}{\milli\metre} & G\\
Effort scale, motor J0 & $e_a$ & \SI{0.0745}{\newton\per\eu} (\SI{0.60}{\milli\newton\metre\per\eu} at J2) & W\\
Effort scale, motors J3, J4 & $e_c$ & \SI{0.046}{\newton\per\eu} (\SI{0.46}{\milli\newton\metre\per\eu}) & W\\
Friction growth with tendon force & $\mu_f$ & 0.10 & W\\
Dry friction J1, J2, J3, J4 & $f_r$ & 62.5, 55.4, 95.8, \SI{51.5}{\eu} & R\\
Friction-spring deflection & $z_s$ & 0.025, 0.036, 0.040, \SI{0.022}{\radian} & R\\
Passive torque offset & $p_z$ & $-12.1$, $-49.7$, $-8.7$, \SI{-26.9}{\eu} & R\\
Passive torque slope & $p_s$ & 30.8, 28.2, 16.8, \SI{52.6}{\eu\per\radian} & R\\
\bottomrule
\end{tabular}
\end{table}

\section{Results: first finger}
\label{sec:results}

\subsection{Free motion}
\begin{figure}[!t]
\centering
\includegraphics[width=0.82\textwidth]{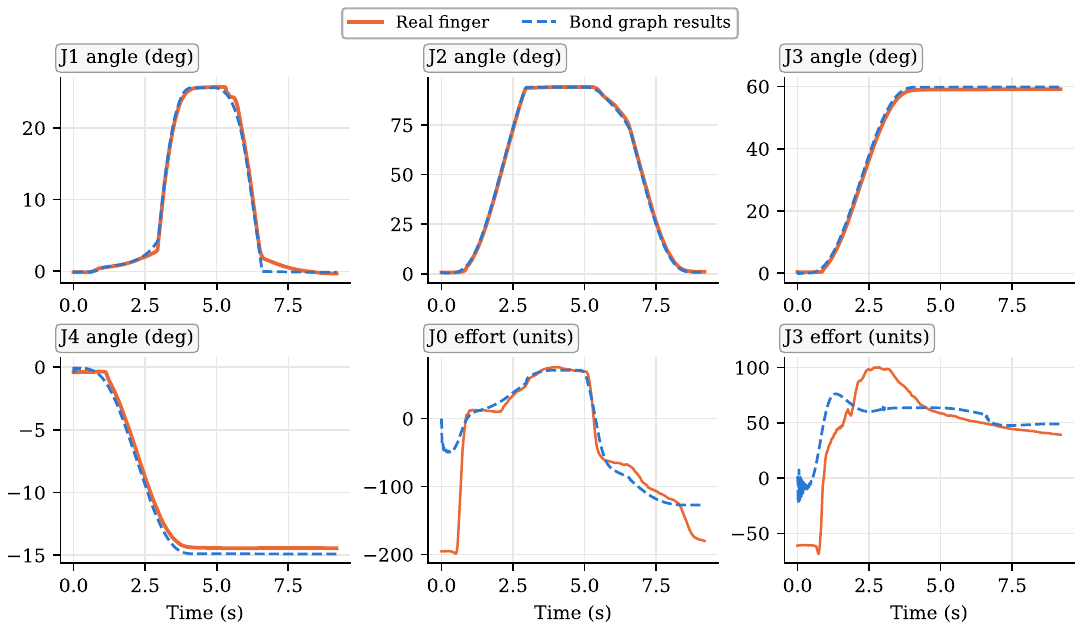}
\caption{Slow test (\SI{4}{\second} moves, fitting data): joint angles J1--J4 and effort of motors J0 and J3, real finger (mean of three runs) and bond graph.}
\label{fig:slow}
\end{figure}

Figure~\ref{fig:slow} compares the bond graph with the mean of the three slow runs and Table~\ref{tab:free} gives the errors. Joint angles agree within \SI{1}{\degree} RMS. The effort signals agree within \SIrange{5}{19}{\eu} RMS; the largest differences occur at the start of each move, where the real controller's integral and friction-deadband terms act and the simplified controller of the model does not.

\begin{figure}[!t]
\centering
\includegraphics[width=0.82\textwidth]{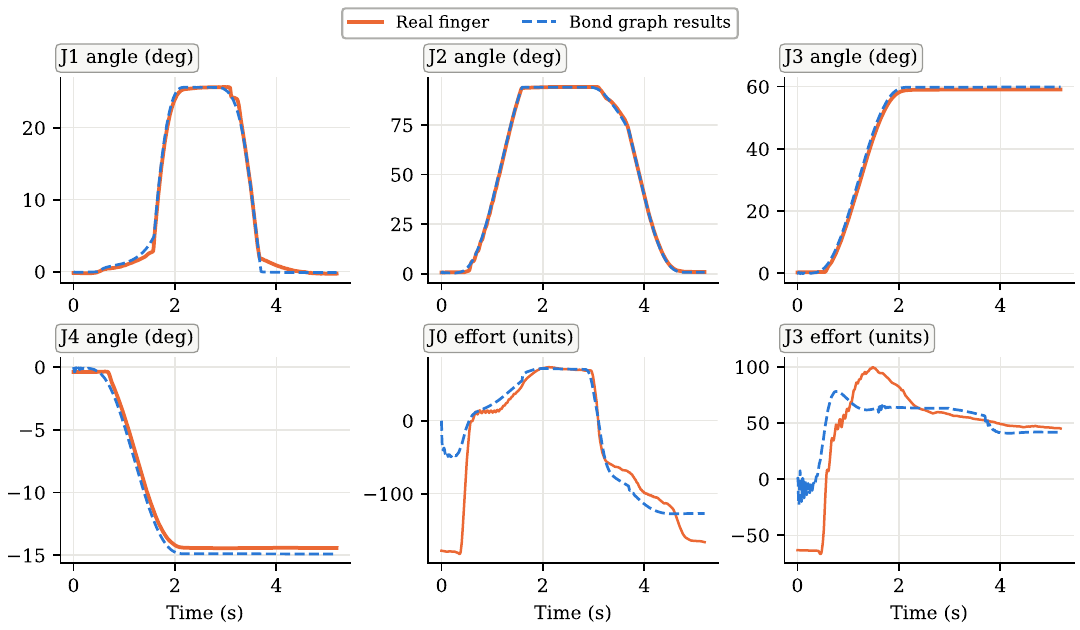}
\caption{Medium test (\SI{2}{\second} moves, validation data not used for fitting).}
\label{fig:medium}
\end{figure}

The medium test (Fig.~\ref{fig:medium}) was not used for fitting. The errors are of the same size as for the slow test (Table~\ref{tab:free}), and the holding efforts after the move \SIlist{70;61;38}{\eu} for J0, J3 and J4 on the real finger are predicted as \SIlist{71;63;36}{\eu}. That the same parameters fit both speeds equally well shows that the finger is friction-dominated and that the remaining rate-dependent losses are small, in line with the small joint viscous damping of the model.

\begin{table}[!t]
\centering
\caption{Free-motion errors of the bond graph against the real first finger (mean of three runs).}
\label{tab:free}
\small
\begin{tabular}{lcccccccc}
\toprule
 & \multicolumn{4}{c}{Angle RMS / max (\si{\degree})} & \multicolumn{3}{c}{Effort RMS (\si{\eu})} \\
\cmidrule(lr){2-5}\cmidrule(lr){6-8}
Test & J1 & J2 & J3 & J4 & J0 & J3 & J4\\
\midrule
Slow (fit) & 0.62/2.12 & 0.74/1.63 & 0.94/1.52 & 0.50/0.82 & 16 & 19 & 5\\
Medium (validation) & 0.59/1.83 & 0.62/2.37 & 1.08/2.04 & 0.54/0.94 & 16 & 15 & 9\\
\bottomrule
\end{tabular}
\end{table}

\subsection{Effort scale and load-dependent friction}
\label{sec:weight}
\begin{figure}[!t]
\centering
\includegraphics[width=0.6\textwidth]{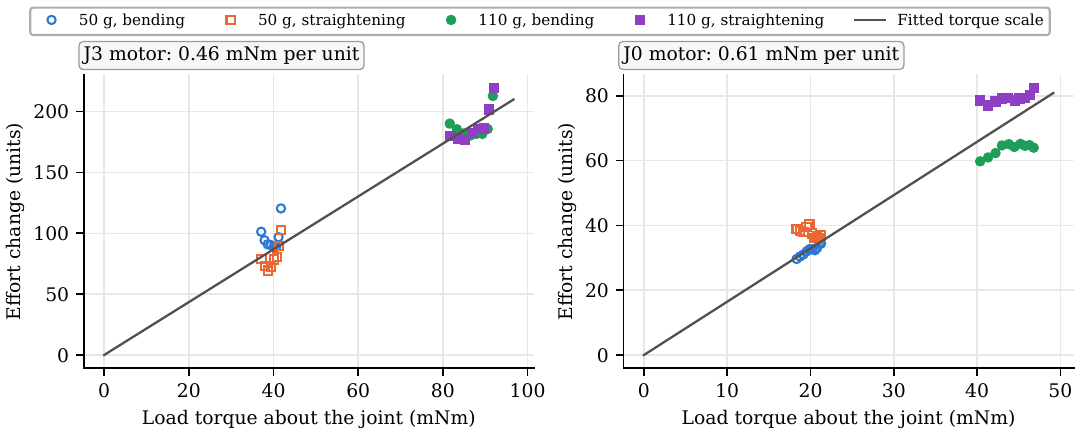}
\caption{Weight test: change of effort against the gravity torque of the weight about the moving joint, for \SIlist{50;110}{\gram}, bending and straightening. The line is the fitted torque scale through the origin.}
\label{fig:weight}
\end{figure}

Figure~\ref{fig:weight} plots the change of effort against the gravity torque of the weight. For the J3 motor the slope gives \SI{0.46}{\milli\newton\metre\per\eu} (\SI{\pm 11}{\percent}); for the J0 motor \SI{0.61}{\milli\newton\metre\per\eu} (\SI{\pm 14}{\percent}) about J2, i.e.\ \SI{0.0745}{\newton\per\eu} of tendon force with the \SI{8.05}{\milli\metre} pulley. The friction of the J0 transmission grows with load, from \SI{55}{\eu} unloaded to \SI{59}{\eu} with \SI{50}{\gram} and \SI{64}{\eu} with \SI{110}{\gram}, which gives $\mu_f=0.10$ in Eq.~\eqref{eq:loadfric}; the J3 friction shows no clear trend. Between sessions the J3 zero moved by \SIrange{50}{75}{\eu}, which is as large as the effect of the \SI{110}{\gram} weight: an unloaded run from another session as baseline would have given a scale error of tens of percent. Taking the baseline from the same session, before the first weight, is therefore part of the protocol.

\subsection{Fingertip press}
\label{sec:press}

In the press the J0 target rises in 99 steps; 72 of them have the pad on the block. The peak scale reading was \SI{217}{\gram}. The real finger showed a clear pattern: J2 stopped moving at about \SI{53}{\degree} while J1 kept curling to about \SI{16}{\degree}, and on release J2 stayed at \SI{50}{\degree}. The thumb and the other fingers stayed clear throughout.

This pattern matters for identification. A moment balance that assumes both distal joints transmit the tendon torque to the tip gives a J0 torque scale of \SI{0.89}{\milli\newton\metre\per\eu}, \SI{48}{\percent} above the weight test. With J2 held by static friction, only the J1 balance is free of unknown friction, and it gives a scale within \SI{7}{\percent} of the weight-test value. The friction during contact, taken as half the gap between pressing and releasing, is about \SI{81}{\eu} (\SI{75}{\eu} in a first press), compared with \SIrange{55}{60}{\eu} in free motion.

\begin{figure}[!t]
\centering
\includegraphics[width=0.92\textwidth]{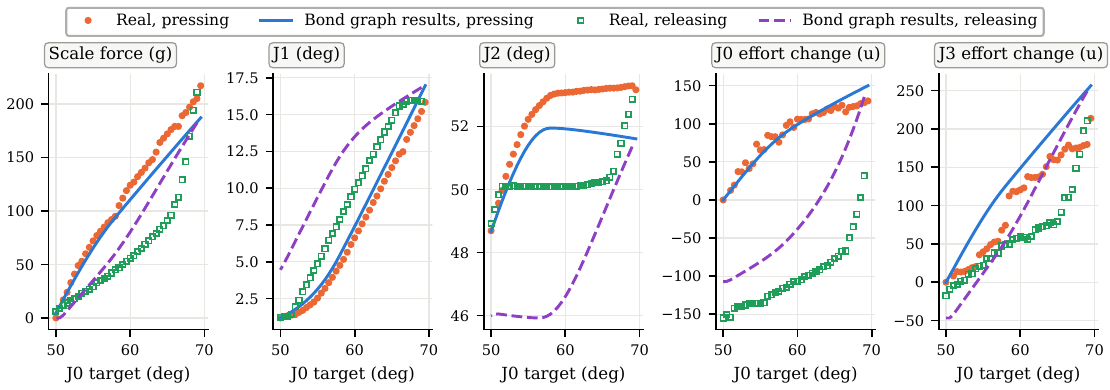}
\caption{Fingertip press with the J0 motor: scale force, J1 and J2 angles and the effort change of motors J0 and J3 against the J0 target, real finger and bond graph results (parameters from Tests 1--2 only, not refitted to the press), pressing and releasing.}
\label{fig:press}
\end{figure}

The bond graph was then run with the parameters identified from Tests 1 and 2 only, adding a sponge stiffness of \SI{183}{\newton\per\metre} and the measured block height and wrist angle. Figure~\ref{fig:press} shows the result. Without any refitting the model reproduces the locking of J2 (at \SI{52}{\degree}) while J1 curls (to \SI{17}{\degree}), and predicts a peak force of \SI{187}{\gram}, \SI{14}{\percent} below the measurement. Over the whole press the RMS errors are \SI{21}{\gram} in force, \SI{2.4}{\degree} in J1 and J2, and \SIlist{59;48}{\eu} in the effort change of J0 and J3. The largest difference is on release, where the model lets J2 open to \SI{46}{\degree} while the real joint stays at \SI{50}{\degree}.

Increasing the friction of J1/J2 by \SI{40}{\percent} and the friction-spring stiffness by four times reduces the effort errors of the press to \SIlist{26;29}{\eu}, but raises the J2 error of the medium free-motion test from \SI{0.62}{\degree} to \SI{1.10}{\degree} RMS. No single set of Dahl parameters fits both free motion and contact. The free-motion parameters are therefore kept, and the press is reported as an independent prediction.

\subsection{Comparison with a frictionless-joint model}
\label{sec:ideal}
\begin{figure}[!t]
\centering
\includegraphics[width=0.85\textwidth]{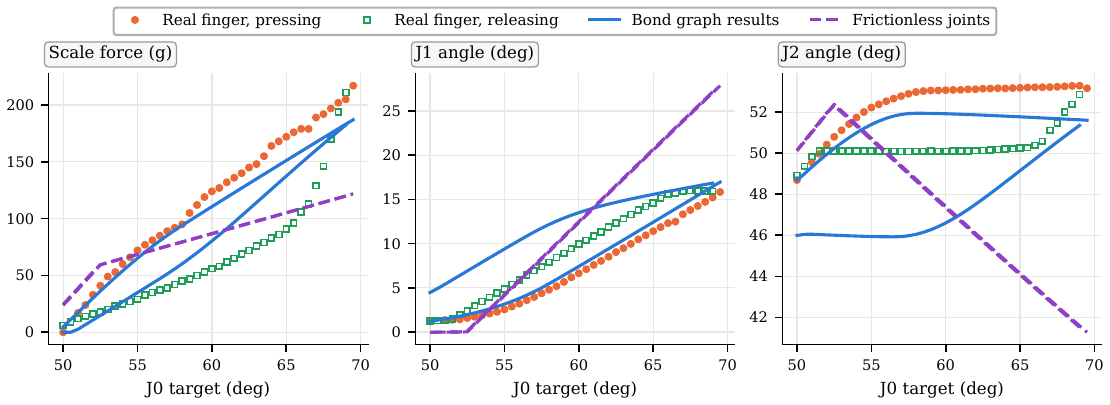}
\caption{Fingertip press with the J0 motor: real finger, bond graph results, and the same bond graph with the dry friction of all joints removed (frictionless joints, as in rigid-body simulators). Without friction the middle joint J2 opens, the distal joint J1 curls almost twice as far and the peak force is \SI{44}{\percent} low.}
\label{fig:ideal}
\end{figure}

Rigid-body simulators usually drive each joint by an ideal actuator with viscous damping and no dry friction~\citep{todorov2012mujoco}. To isolate what the friction description contributes, the press was simulated again with the same bond graph, parameters, contact and reference, but with the dry friction of all joints removed: the slip level $\tau_c$ of every locking element was set to almost zero and the load dependence $\mu_f$ to zero, so that only the viscous joint damping, the passive torque and the tendon elasticity remain. Figure~\ref{fig:ideal} compares the result with the measurement and with the full model.

Without friction, nothing holds the middle joint. As the J0 target rises, the common tendon force bends the distal joint, whose lever on the contact is shorter, and the middle joint opens from \SI{52}{\degree} to \SI{41}{\degree}, while the real middle joint bends to \SI{53}{\degree} early in the press and then stays there. The distal joint curls to \SI{28}{\degree}, almost twice the measured \SI{16}{\degree}. Because the finger reaches the commanded J0 by a different posture, it presses less: the peak force is \SI{122}{\gram}, \SI{44}{\percent} below the measured \SI{217}{\gram}, against \SI{187}{\gram} for the full model. The frictionless model also shows no difference between pressing and releasing, whereas the real finger and the full model both show the hysteresis of the scale force and the locked middle joint on release. The posture and force of a finger in contact are thus set by the friction of its transmission; a joint-level model without it cannot predict either.

\section{Middle and ring fingers}
\label{sec:mfrf}

The middle and ring fingers have the same transmission, link lengths and motors as the first finger, so the bond graph of Fig.~\ref{fig:bg} applies unchanged; only the parameter values differ. Their identification uses the hanging-weight test of Section~\ref{sec:weight}, extended by two unloaded tests for joints that the weight sweeps do not move: a J3 sweep from \SI{0}{\degree} to \SI{60}{\degree} and back, twice, and an abduction test in which J4 moves to $\pm\SI{8}{\degree}$, twice. The free-motion tests at two speeds were not repeated on these fingers.

\paragraph{Changes to the test} Three changes were needed on the real hand, each found by the safety supervisor stopping a test. First, when J3 moved through small angles with the J0 target at \SI{0}{\degree}, the distal joints sat on their straight stop and the J0 effort wound up to the limit; J1+J2 is therefore held at \SI{20}{\degree} whenever J3 or J4 changes between tests. Second, the J3 of the middle finger stops mechanically at about \SI{87.5}{\degree}, so a \SI{90}{\degree} target pushed it into the stop; the abduction test therefore runs at J3 $=\SI{75}{\degree}$, where the finger still clears both neighbours by at least \SI{4.3}{\milli\metre} in the geometric model. Third, the effort units differ between motors, so the stop is set per joint (\SI{350}{\eu} for J0 and J3, \SI{300}{\eu} for J4, and \SI{420}{\eu} for J3 of the ring finger, whose unloaded sweep already reaches \SI{349}{\eu}), always below the driver's own torque limit; before the first weight the script now predicts the loaded peak from the unloaded run and refuses weights that would come within \SI{20}{\eu} of a stop. The ring finger was therefore loaded with \SI{25}{\gram}; two \SI{50}{\gram} runs that stopped during the first straightening were kept for their complete bending part.

\paragraph{Effort scales} The weight test gives each motor its own scale (Table~\ref{tab:fingers}). The middle finger reads \SI{0.33}{\milli\newton\metre\per\eu} for J0 and \SI{1.16}{\milli\newton\metre\per\eu} for J3 ($\pm\SI{6}{\percent}$ and $\pm\SI{10}{\percent}$ over four load cases), against 0.61 and 0.46 for the first finger: the gauges of nominally identical motors differ by a factor of up to 2.5. Every strain gauge of the ring finger reads with the opposite sign, which was confirmed independently from the direction in which the friction effort follows the motion. Its J0 scale is \SI{0.23}{\milli\newton\metre\per\eu}. For its J3 the small \SI{25}{\gram} signal gives \SIrange{0.5}{1.5}{\milli\newton\metre\per\eu} in single directions; the direction average, in which friction cancels, gives \SI{0.76}{\milli\newton\metre\per\eu} at \SI{25}{\gram} and \SI{0.80}{\milli\newton\metre\per\eu} from the bending and partial straightening at \SI{50}{\gram}, and \SI{0.78}{\milli\newton\metre\per\eu} is used. Without a per-motor calibration, the effort signals of different fingers cannot be compared or used as forces.

\paragraph{Identification by replay} The friction, friction-spring and passive-torque parameters of J2, J3 and J4 and the J1 friction were fitted to the four unloaded tests of each finger. Because these tests are sequences of several moves, the bond graph was driven by the recorded reference of the trajectory controller instead of its own single minimum-jerk move, and started from the recorded pose; with the model's own reference this replay reproduces the original bond graph simulation to \SI{1e-4}{\degree}. The J1 spring and passive terms were kept at the first-finger values, because J1 does not move in these tests: J2 takes the J0 motion first, as the one-way coupling requires. For the ring finger the J1 friction ends at the upper bound of the fit, so only a lower limit is identified. The loaded runs were not used for fitting; they were replayed with the hanging weight in the model ($W_t$ at $L_w=\SI{20}{\milli\metre}$), and these bond graph results are compared with the measurements without any refitting. As a cross-check, the first-finger model, identified earlier from free motion, was replayed on the first finger's weight-test sweeps without any change.

\begin{figure}[!t]
\centering
\includegraphics[width=0.85\textwidth]{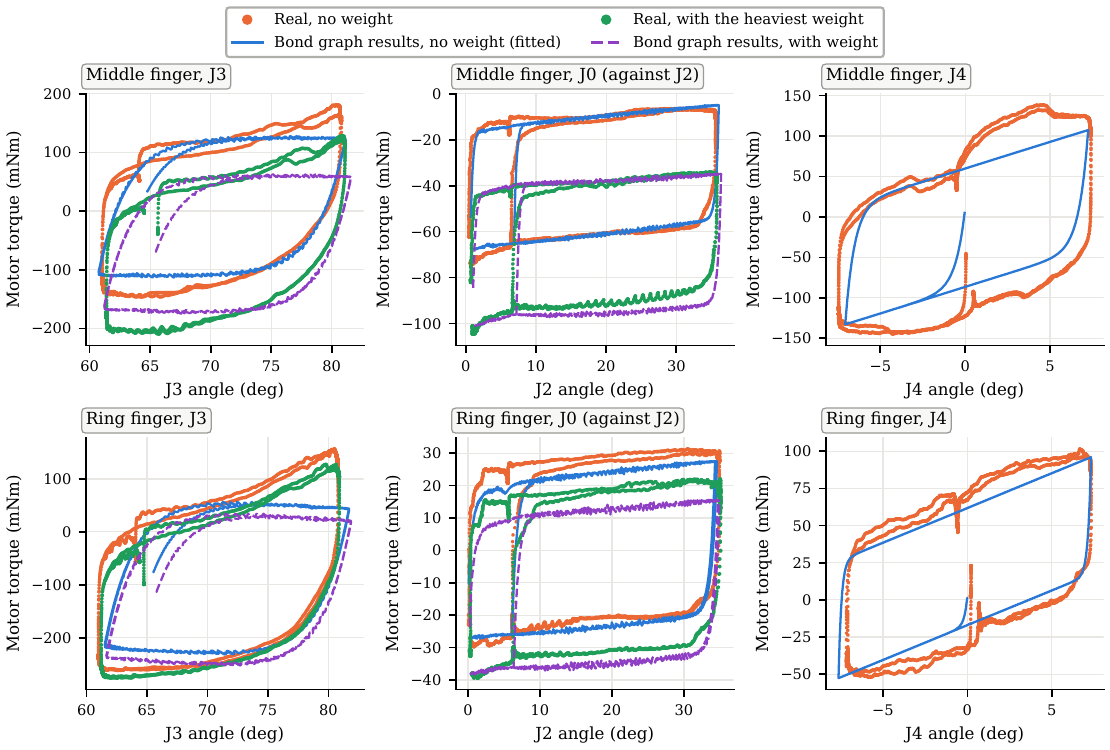}
\caption{Middle (top) and ring (bottom) fingers: motor torque against joint angle in the weight-test sweeps, real finger and bond graph. Unloaded runs were used for the fit; the runs with the heaviest weight (\SI{75}{\gram} for the middle and \SI{25}{\gram} for the ring finger) are bond graph results with the weight added to the model, not used in the fit. Torque is the effort times the motor's own scale from the weight test (ring finger sign reversed).}
\label{fig:mfrf}
\end{figure}

\paragraph{Results} Table~\ref{tab:fingers} and Fig.~\ref{fig:mfrf} summarise the result. On every run the joint angles are reproduced within \SI{0.9}{\degree} RMS. The effort of the moving joint is reproduced with an RMS error of \SIrange{9}{28}{\eu} for the middle finger and \SIrange{21}{72}{\eu} for the ring finger; the largest value, J3 of the ring finger, is \SI{14}{\percent} of its friction band of about $\pm\SI{250}{\eu}$. With the weights, the errors stay at the same level (middle finger J3 \SIlist{32;35}{\eu} at \SIlist{50;75}{\gram}, ring finger J3 \SI{68}{\eu} at \SI{25}{\gram}), so the model predicts how the friction loops shift under load. In physical units the J3 friction is \SI{44}{\milli\newton\metre} for the first finger but \SI{118}{\milli\newton\metre} and \SI{144}{\milli\newton\metre} for the middle and ring fingers, while the J0 friction is smaller (\SIrange{21}{22}{\milli\newton\metre} against \SI{33}{\milli\newton\metre}); the passive stiffness of J4 is also much higher. The fingers of one hand therefore need separate parameters, and the procedure provides them from a few short runs per finger. Figure~\ref{fig:mfrf} also shows what the model does not capture: the real J3 loops rise towards the end of each branch, which suggests a friction that grows with the tendon load at J3 as it does at J1 and J2 (Eq.~\eqref{eq:loadfric}), and the J4 loops are S-shaped rather than linear.

\begin{table}[!t]
\centering
\caption{Comparison of the three fingers. Replay errors are for the weight-test sweeps; for the first finger they are an independent check of the model identified from free motion, for the middle and ring fingers the unloaded runs were fitted and the loaded runs are bond graph results not used in the fit.}
\label{tab:fingers}
\small
\resizebox{\textwidth}{!}{\begin{tabular}{@{}lccc@{}}
\toprule
 & \FF & \MF & \RF\\
\midrule
Effort scale J0 (\si{\milli\newton\metre\per\eu}) & 0.61 & 0.33 & $-0.23$\\
Effort scale J3 (\si{\milli\newton\metre\per\eu}) & 0.46 & 1.16 & $-0.78$\\
Dry friction J2/J3/J4 (\si{\eu}) & 55/96/52 & 66/101/63 & 93/185/50\\
Dry friction J0/J3/J4 (\si{\milli\newton\metre}) & 33/44/24 & 22/118/73 & 21/144/39\\
Passive slope J4 (\si{\eu\per\radian}) & 53 & 329 & 350\\
Angle RMS, worst run, J1/J2/J3/J4 (\si{\degree}) & 0.47/0.68/0.87/0.49 & 0.22/0.45/0.87/0.39 & 0.32/0.47/0.89/0.48\\
Effort RMS J0/J3/J4, no weight (\si{\eu}) & 21/81/20 & 9/28/23 & 21/72/28\\
Effort RMS J0/J3, with weight (\si{\eu}) & 15--17/62--81 & 10--12/32--35 & 23/68\\
\bottomrule
\end{tabular}}
\end{table}

\section{Discussion}
\label{sec:discussion}

\paragraph{What the bond graph adds}
A joint-level model with ideal actuators cannot show the behaviour seen in the press: that a blocked fingertip makes the coupled tendon drive only one of its two joints. In the bond graph this follows from the structure one tendon force acting on two pulleys, each joint with its own locking friction and appears without fitting. Removing the friction from the same model (Fig.~\ref{fig:ideal}) makes the middle joint open by \SI{11}{\degree} and the force drop by \SI{44}{\percent}, which shows that it is the friction description, not the kinematics, that produces the behaviour. For grasp planning and control this is relevant: the posture of the distal joints under contact depends on the history of the motion and on friction, not only on the commanded J0 angle. The same structure explains why a naive force calibration from a press is wrong by almost half.

\paragraph{Friction is the main effect}
The finger is friction-dominated: the dry friction of each joint (\SIrange{50}{100}{\eu}) is of the same order as the holding efforts (\SIrange{36}{71}{\eu}), and fits at two speeds give equal errors. For simulation-based learning this suggests that randomising or modelling dry friction at each joint is more important than tuning damping.

\paragraph{Sensor drift}
The \SIrange{50}{75}{\eu} drift of the strain-gauge zero between sessions is comparable to the loads in light grasps. Any use of the effort signal as a force measurement needs a zero reference taken shortly before, as the protocol does.

\subsection{Limitations}
\label{sec:limits}
(i) The Dahl element has a single state per joint, and contact friction is about \SI{35}{\percent} higher than free-motion friction; a load-dependent pre-sliding model such as LuGre~\citep{canudas1995lugre} or the generalised Maxwell-slip model~\citep{albender2005gms} is the natural next step. (ii) The hand's controller (with integral, deadband and torque-limiter terms) is approximated by a proportional position law with feed-forward, which causes most of the effort error at the start of each move. (iii) The J3 and J4 pulley radius (\SI{10}{\milli\metre}) is assumed; the torque scales from the weight test do not depend on it, but the tendon forces do. (iv) The tendon stiffness and damping are assumed; the tests are slow enough that they hardly affect the joint motion. (v) The press test with motor J3 gave too few contact steps for a result. (vi) The middle and ring fingers were identified from quasi-static sweeps only; their J1 terms are not identifiable from these tests, and their J3 loops point to load-dependent friction at J3 as well. (vii) The side (abduction) motion of J4 is modelled and was tested only in free motion over a small range ($-\SI{15}{\degree}$ for the first finger, $\pm\SI{8}{\degree}$ at J3 $=\SI{75}{\degree}$ for the middle and ring fingers, limited by the neighbouring fingers); no side force was applied at the fingertip, so lateral contact, as in a side or pinch grasp, is not validated, and the J4 effort scale was not calibrated by weights but taken equal to that of the J3 motor of the same finger. (viii) Only one hand was tested.

\section{Conclusion}
\label{sec:conclusion}
A complete, energy-consistent bond graph of a coupled tendon-driven finger of the Shadow Dexterous Hand was built, with locking friction realised as bond-graph elements, and identified using only the hand's own sensors, hanging weights and a kitchen scale. On the first finger the model predicts an independent motion within about \SI{1}{\degree} RMS and holding efforts within a few units, and without refitting reproduces the static-friction locking of the middle joint under fingertip contact and the peak contact force within \SI{14}{\percent}, while a frictionless-joint version of the model gets the posture wrong and the force \SI{44}{\percent} low. The experiments also exposed a strain-gauge zero drift that must be handled in any force estimate, and a contact friction higher than free-motion friction that single-state friction models cannot capture. For the middle and ring fingers, the same model with per-finger parameters reproduces the joint angles within \SI{0.9}{\degree} RMS and predicts the friction loops under load, and the calibration showed that each motor's effort signal needs its own scale and sign. Future work will add load-dependent pre-sliding friction, model the hand's controller in full, extend the model to the little finger and thumb, and use it as a physically grounded simulator for learning contact-rich manipulation.

\section*{Author Contributions}
Rajmeet Singh, Manveen Kaur and Shahpour Alirezaee: conceptualization, methodology, software, investigation, formal analysis, writing -- original draft.

\section*{Acknowledgements}
The authors thank MBZUAI and the University of Windsor for supporting this work.

\section*{Declaration of Competing Interest}
The authors declare that they have no known competing financial interests or personal relationships that could have appeared to influence the work reported in this paper.

\section*{Funding}
No funding for this research work.

\section*{Data and Code Availability}
The bond graph model files of the three fingers, the test scripts and the recorded data are available from the corresponding author upon request.

\bibliography{refs}

@article{openai2020dexterous,
  author  = {{OpenAI} and Andrychowicz, Marcin and Baker, Bowen and Chociej, Maciek and J{\'o}zefowicz, Rafa{\l} and McGrew, Bob and Pachocki, Jakub and Petron, Arthur and Plappert, Matthias and Powell, Glenn and Ray, Alex and Schneider, Jonas and Sidor, Szymon and Tobin, Josh and Welinder, Peter and Weng, Lilian and Zaremba, Wojciech},
  title   = {Learning dexterous in-hand manipulation},
  journal = {The International Journal of Robotics Research},
  volume  = {39},
  number  = {1},
  pages   = {3--20},
  year    = {2020}
}

@inproceedings{li2024identification,
  author    = {Li, Junnan and Chen, Lingyun and Ringwald, Johannes and Pozo Fortuni{\'c}, Edmundo and Ganguly, Amartya and Haddadin, Sami},
  title     = {Identification and validation of the dynamic model of a tendon-driven anthropomorphic finger},
  booktitle = {IEEE/RSJ International Conference on Intelligent Robots and Systems (IROS)},
  year      = {2024},
  doi       = {10.1109/IROS58592.2024.10801538}
}

@article{tigue2020bondgraph,
  author  = {Tigue, James A. and King, Raymond J. and Mascaro, Stephen A.},
  title   = {Simultaneous kinematic and contact force modeling of a human finger tendon system using bond graphs and robotic validation},
  journal = {Journal of Dynamic Systems, Measurement, and Control},
  volume  = {142},
  number  = {3},
  pages   = {031007},
  year    = {2020},
  doi     = {10.1115/1.4045494}
}

@phdthesis{king2015thesis,
  author = {King, Raymond J.},
  title  = {Development and validation of a bond graph tendon model of the human finger with the Anatomically Correct Testbed ({ACT}) hand},
  school = {University of Utah},
  year   = {2015}
}

@article{vaz2015extensor,
  author  = {Vaz, Anand and Singh, Kuldip and Dauphin-Tanguy, Genevi{\`e}ve},
  title   = {Bond graph model of extensor mechanism of finger based on hook-string mechanism},
  journal = {Mechanism and Machine Theory},
  volume  = {91},
  pages   = {187--208},
  year    = {2015},
  doi     = {10.1016/j.mechmachtheory.2015.03.011}
}

@article{uppal2022phalange,
  author  = {Uppal, Sandeep Kumar and Vaz, Anand},
  title   = {Bond graph modeling of muscle-tendon actuation of a phalange},
  journal = {Computer Assisted Methods in Engineering and Science},
  volume  = {29},
  number  = {3},
  pages   = {197--227},
  year    = {2022},
  doi     = {10.24423/cames.411}
}

@inproceedings{korrapati2016prosthetic,
  author    = {Korrapati, Mallikarjuna and Sahoo, Sabyasachi and Hota, Roshan Kumar and Kumar, Cheruvu Siva},
  title     = {Bond graph modelling of a tendon driven prosthetic hand finger for motion and impedance control},
  booktitle = {International Conference on Robotics and Automation for Humanitarian Applications (RAHA)},
  year      = {2016}
}

@inproceedings{palli2006tendon,
  author    = {Palli, Gianluca and Melchiorri, Claudio},
  title     = {Model and control of tendon-sheath transmission systems},
  booktitle = {IEEE International Conference on Robotics and Automation (ICRA)},
  year      = {2006}
}

@phdthesis{palli2007thesis,
  author = {Palli, Gianluca},
  title  = {Model and control of tendon actuated robots},
  school = {University of Bologna},
  year   = {2007}
}

@article{agrawal2010cable,
  author  = {Agrawal, Varun and Peine, William J. and Yao, Bin},
  title   = {Modeling of transmission characteristics across a cable-conduit system},
  journal = {IEEE Transactions on Robotics},
  volume  = {26},
  number  = {5},
  pages   = {914--924},
  year    = {2010},
  doi     = {10.1109/TRO.2010.2064014}
}

@article{choi2020ambidex,
  author  = {Choi, Keunjun and Kwon, Jaewoon and Lee, Taeyoon and Park, Changwoo and Pyo, Jinwon and Lee, Choongin and Lee, SungPyo and Kim, Inhyeok and Seok, Sangok and Kim, Yong-Jae and Park, Frank Chongwoo},
  title   = {A hybrid dynamic model for the {AMBIDEX} tendon-driven manipulator},
  journal = {Mechatronics},
  volume  = {69},
  pages   = {102398},
  year    = {2020},
  doi     = {10.1016/j.mechatronics.2020.102398}
}

@article{lee2003tendon,
  author  = {Lee, Yueh-Hua and Lee, Jyh-Jone},
  title   = {Modeling of the dynamics of tendon-driven robotic mechanisms with flexible tendons},
  journal = {Mechanism and Machine Theory},
  volume  = {38},
  pages   = {1431--1447},
  year    = {2003}
}

@techreport{dahl1968solid,
  author      = {Dahl, Philip R.},
  title       = {A solid friction model},
  institution = {The Aerospace Corporation},
  address     = {El Segundo, CA},
  number      = {TOR-0158(3107-18)-1},
  year        = {1968}
}

@article{canudas1995lugre,
  author  = {Canudas de Wit, Carlos and Olsson, Hans and {\AA}str{\"o}m, Karl Johan and Lischinsky, Pablo},
  title   = {A new model for control of systems with friction},
  journal = {IEEE Transactions on Automatic Control},
  volume  = {40},
  number  = {3},
  pages   = {419--425},
  year    = {1995}
}

@article{albender2005gms,
  author  = {Al-Bender, Farid and Lampaert, Vincent and Swevers, Jan},
  title   = {The generalized {M}axwell-slip model: a novel model for friction simulation and compensation},
  journal = {IEEE Transactions on Automatic Control},
  volume  = {50},
  number  = {11},
  pages   = {1883--1887},
  year    = {2005},
  doi     = {10.1109/TAC.2005.858676}
}

@article{armstrong1994survey,
  author  = {Armstrong-H{\'e}louvry, Brian and Dupont, Pierre and Canudas de Wit, Carlos},
  title   = {A survey of models, analysis tools and compensation methods for the control of machines with friction},
  journal = {Automatica},
  volume  = {30},
  number  = {7},
  pages   = {1083--1138},
  year    = {1994}
}

@book{karnopp2012system,
  author    = {Karnopp, Dean C. and Margolis, Donald L. and Rosenberg, Ronald C.},
  title     = {System Dynamics: Modeling, Simulation, and Control of Mechatronic Systems},
  edition   = {5th},
  publisher = {Wiley},
  address   = {Hoboken, NJ},
  year      = {2012}
}

@book{borutzky2010bond,
  author    = {Borutzky, Wolfgang},
  title     = {Bond Graph Methodology: Development and Analysis of Multidisciplinary Dynamic System Models},
  publisher = {Springer},
  address   = {London},
  year      = {2010}
}

@book{mukherjee2006bond,
  author    = {Mukherjee, Amalendu and Karmakar, Ranjit and Samantaray, Arun Kumar},
  title     = {Bond Graph in Modeling, Simulation and Fault Identification},
  publisher = {I.K. International},
  address   = {New Delhi},
  year      = {2006}
}

@inproceedings{todorov2012mujoco,
  author    = {Todorov, Emanuel and Erez, Tom and Tassa, Yuval},
  title     = {{MuJoCo}: A physics engine for model-based control},
  booktitle = {IEEE/RSJ International Conference on Intelligent Robots and Systems (IROS)},
  pages     = {5026--5033},
  year      = {2012}
}

@misc{menagerie2022,
  author       = {Zakka, Kevin and Tassa, Yuval and {MuJoCo Menagerie Contributors}},
  title        = {{MuJoCo Menagerie}: A collection of high-quality simulation models for {MuJoCo}},
  howpublished = {\url{https://github.com/google-deepmind/mujoco_menagerie}},
  year         = {2022}
}

@manual{shadow2024spec,
  organization = {{Shadow Robot Company}},
  author       = {{Shadow Robot Company}},
  title        = {Shadow Dexterous Hand Technical Specification},
  address      = {London, UK},
  note         = {Release February 2021},
  year         = {2021}
}

@article{singh2019biped,
  author  = {Singh, Rajmeet and Bera, Tarun Kumar},
  title   = {Bond graph approach for dynamic modelling of the biped robot and application to obstacle avoidance},
  journal = {Journal of the Brazilian Society of Mechanical Sciences and Engineering},
  volume  = {41},
  pages   = {444},
  year    = {2019},
  doi     = {10.1007/s40430-019-1957-7}
}

@article{singh2019fdi,
  author  = {Singh, Rajmeet and Bera, Tarun Kumar},
  title   = {Fault detection, isolation and reconfiguration of a bipedal-legged robot},
  journal = {SIMULATION},
  volume  = {95},
  pages   = {955--977},
  year    = {2019},
  doi     = {10.1177/0037549718803716}
}

@article{soharu2019quadruped,
  author  = {Soharu, Garima and Singh, Rajmeet and Bera, Tarun Kumar},
  title   = {Bond graph modelling and simulation of planar quadruple robot with different gaits},
  journal = {Arabian Journal for Science and Engineering},
  year    = {2019},
  doi     = {10.1007/s13369-019-03766-1}
}

@article{singh2021navigation,
  author  = {Singh, Rajmeet and Bera, Tarun Kumar},
  title   = {Navigation model for four-wheel mobile robot: a bond graph and robot operating system approach},
  journal = {International Journal of Robotics and Automation},
  volume  = {36},
  number  = {5},
  year    = {2021}
}

@article{singh2022obstacle,
  author  = {Singh, Rajmeet and Bera, Tarun Kumar and Chatti, Nizar},
  title   = {A real-time obstacle avoidance and path tracking strategy for a mobile robot using machine-learning and vision-based approach},
  journal = {SIMULATION},
  volume  = {98},
  number  = {9},
  year    = {2022},
  doi     = {10.1177/00375497221091592}
}

@article{singh2022manipulator,
  author  = {Singh, Rajmeet and Lamba, Manvir Singh and Bera, Tarun Kumar},
  title   = {Trajectory tracking of 4-{DOF} robot manipulator: a bond graph approach},
  journal = {International Journal of Mechatronics and Automation},
  volume  = {9},
  number  = {4},
  pages   = {180--191},
  year    = {2022}
}

@incollection{kumar2021segway,
  author    = {Kumar, Ashish and Singh, Rajmeet and Bera, Tarun Kumar and Singla, Ashish},
  title     = {{PI} control based modelling of {S}egway using bond graph},
  booktitle = {Lecture Notes in Mechanical Engineering},
  publisher = {Springer},
  address   = {Singapore},
  pages     = {69--81},
  year      = {2021}
}

@incollection{kumar2022pendulum,
  author    = {Kumar, Ashish and Singh, Rajmeet and Bera, Tarun Kumar and Singla, Ashish},
  title     = {Heuristic controller design for inverted pendulum using bond graph approach},
  booktitle = {Recent Advances in Mechanical Engineering},
  series    = {Lecture Notes in Mechanical Engineering},
  publisher = {Springer},
  address   = {Singapore},
  year      = {2022},
  doi       = {10.1007/978-981-19-2188-9_50}
}

@incollection{singh2020engine,
  author    = {Singh, Rajmeet and Singh, Joypreet and Bera, Tarun Kumar},
  title     = {Bond graph based modeling of four cylinder in-line engine},
  booktitle = {Advances in IC Engines},
  series    = {Lecture Notes in Mechanical Engineering},
  publisher = {Springer},
  address   = {Singapore},
  pages     = {795--806},
  year      = {2020}
}

\end{document}